\documentclass{article}
\usepackage{arxiv}
\usepackage[T1]{fontenc}    
\usepackage{natbib}
\usepackage{hyperref}       
\usepackage{url}            
\usepackage{booktabs}       
\usepackage{amsfonts}       
\usepackage{nicefrac}       
\usepackage{microtype}      
\usepackage{lipsum}
\usepackage{graphicx}
\graphicspath{ {./images/} }
\usepackage[multiple]{footmisc}
\usepackage{subcaption}
\usepackage{amssymb}
\usepackage{makecell}
\usepackage{multirow}%
\usepackage{wrapfig}
\usepackage[final]{listings}
\usepackage[framemethod=tikz]{mdframed}%
\usepackage{amsmath,amsfonts,amsthm}%
\usepackage{cleveref}
\usepackage[table]{xcolor}
\usepackage{adjustbox}
\usepackage{booktabs}

\usepackage{natbib}
\usepackage{bibentry}

\definecolor{codegreen}{rgb}{0,0.6,0}
\definecolor{codegray}{rgb}{0.5,0.5,0.5}
\definecolor{codepurple}{rgb}{0.58,0,0.82}
\definecolor{backcolour}{rgb}{0.95,0.95,0.92}

\lstdefinestyle{mystyle}{
    backgroundcolor=\color{backcolour},   
    commentstyle=\color{codegreen},
    keywordstyle=\color{magenta},
    numberstyle=\tiny\color{codegray},
    stringstyle=\color{codepurple},
    basicstyle=\ttfamily\footnotesize,
    breakatwhitespace=false,         
    breaklines=true,                 
    captionpos=b,                    
    keepspaces=true,                 
    numbers=left,                    
    numbersep=5pt,                  
    showspaces=false,                
    showstringspaces=false,
    showtabs=false,                  
    tabsize=2
}

\AtBeginDocument{%
 }

\theoremstyle{definition}
\newtheorem{definition}{Definition}[section]

\newmdenv[
    backgroundcolor=yellow!30,
    linecolor=blue,
    linewidth=1pt,
    roundcorner=4pt, 
    innertopmargin=8pt,
    innerbottommargin=8pt,
    tikzsetting={fill=yellow!5}
]{Coherence}

\newmdenv[
    backgroundcolor=yellow!30,
    linecolor=blue,
    linewidth=1pt,
    roundcorner=4pt, 
    innertopmargin=8pt,
    innerbottommargin=30pt,
    tikzsetting={fill=yellow!5}
]{math-option-prompt}

\newmdenv[
    backgroundcolor=gray!30,
    linecolor=black,
    linewidth=1pt,
    roundcorner=4pt, 
    innertopmargin=2pt,
    innerbottommargin=2pt,
    tikzsetting={fill=blue!5}
]{errorexample}

\newmdenv[
    backgroundcolor=gray!30,
    linecolor=blue,
    linewidth=1pt,
    roundcorner=4pt, 
    innertopmargin=8pt,
    innerbottommargin=30pt,
    tikzsetting={fill=blue!5}
]{commonsolution}

\newcommand{\hlqa}[1]{\textcolor{blue}{#1}}
\newcommand{\hlmath}[1]{\textcolor{violet}{\underline{#1}}}
\newcommand{\qapairCrit}[1]{Answer Verification}
\newcommand{\identQConsistent}[1]{Identical-Question consistency}
\newcommand{\newdataName}[1]{\textsc{ParallelMath}}
\newcommand{\noSoln}[1]{Non-unique solution}
\newcommand{\existSolution}[1]{\noSoln{} detection}

\newcommand{\uniSoln}[1]{Unique Solution}

\newcommand{\secondNewData}[1]{NoUni}

\title{Evaluation framework of Mathematical Reasoning in Vision and Language Models}

\author{
\small
 Kajal Negi \\
  Institute of Science and Technologies of Information ``A. Faedo'' \\ University of Pisa \\
  Pisa, Italy \\
  \texttt{kajal.negi@isti.cnr.it} \\
  }

\begin{document}

\maketitle

\begin{abstract}
Mathematical reasoning has multiple dimensions that cover the spectrum of the subject itself, including canonically arriving at the correct final answer.
This work advocates for a multi-task evaluation framework that assesses mathematical reasoning beyond answer accuracy. A system that truly understands mathematics should respond consistently to equivalent formulations of the same problem, reliably verify proposed solutions, and recognize when a problem has no solution or multiple solutions. 
Accordingly, a multi-faceted evaluation framework comprising four complementary tasks is proposed:
(i)~\emph{Answer Accuracy}, the standard protocol;
(ii)~\emph{\identQConsistent{}}, measuring whether a model returns the same answer for mathematically identical questions;
(iii)~\emph{\qapairCrit{}}, assessing a model's ability to judge the correctness of a given question--answer pair; and
(iv)~\emph{\existSolution{}}, testing whether a model can identify problems that have no solution or infinitely many solutions.
The evaluation covers models from four model families (LLaVA-OneVision, InternLM-XComposer, Qwen, and VL-Rethinker) across five datasets. To support this evaluation, \newdataName{}, a geometry dataset consisting of 782 samples involving polygons and parallel lines, and \secondNewData{}, a 600-sample dataset of problems with no unique solution, is introduced.
The results show that 70B vision-language models outperform 7B models across three datasets, while qwen2.5-vl-7B performs best on \newdataName{}.
These findings highlight the need for broader, multi-dimensional assessment of mathematical reasoning in (M)LLMs for greater reliability and usability.
\end{abstract}






\maketitle

\section{Introduction}

Large Language Models (LLMs) demonstrate exceptional capabilities in generating human-like language, this ability is reflected by their performance on language understanding benchmarks \cite{guo2023evaluating,NEURIPS2019_4496bf24} and general knowledge ones \cite{hendrycks2021measuring,rein2024gpqa}. While originally trained only to ingest text \citep{gpt2} several recent LLMs are trained to also process multimodal inputs (often images) and are therefore called Multimodal Large Language Models (MLLMs) \citep{liu_visual_2023,bai2024qwenvl}. 

Two factors that have contributed to the development of more powerful
LLMs are increases in model size and training-data scale. Notably, more powerful language models have been found to be able to follow instructions and answer complex questions involving also mathematical reasoning abilities, as measured by their ability to correctly answer mathematical questions \citep{Chain-of-thought}. Subsequent studies investigated the mathematical abilities of LLMs \citep{mishra-etal-2022-lila, frieder2023, satpute2024}, more systematically showing that newer more powerful models can achieve human-level performance on certain benchmarks. 

However, with modern LLMs' training datasets containing trillions of tokens, it is challenging to disentangle the role of memorization from genuine reasoning in boosting models' performance when answering mathematical questions. 
In response, recent studies have modified existing math questions to increase difficulty and probe different reasoning patterns.
Specifically, there has been a focus on modifying questions in the GSM8K dataset,
and other math-related benchmark datasets, to make them more challenging and test
different reasoning patterns in LLMs \cite{mirzadeh2025gsmsymbolic,zhou2025gsminfinitellmsbehaveinfinitely,li2024gsmpluscomprehensivebenchmarkevaluating,cobbe2021trainingverifierssolvemath}. 

The relevance of multimodality in mathematics arises from the inherently visual nature of domains such as geometry and diagrammatic reasoning, which require the joint comprehension of textual and visual information. Despite growing multimodal capabilities, the extent to which MLLMs truly \emph{reason} about mathematical content, as opposed to exploiting surface patterns, remains an open question.


A fundamental limitation of current evaluation practice is its near-exclusive reliance on \emph{answer accuracy}: a model is deemed competent if it produces the correct final answer. Yet, a system that genuinely reasons should exhibit several additional properties: it should answer \emph{consistently} when the same problem is presented in equivalent forms; it should be able to \emph{verify} whether a proposed answer is correct; and it should \emph{recognize} when a problem has no solution or admits multiple solutions.

This observation motivates the following research questions:
\begin{itemize}
    \item[\textbf{RQ1.}] Do models produce consistent answers when presented with semantically or visually identical formulations of the same mathematical problem?
    \item[\textbf{RQ2.}] Can models reliably verify the correctness of a given question--answer pair, or do they exhibit classification biases ?
    \item[\textbf{RQ3.}] Can models detect problems that have no solution or that admit infinitely many solutions, rather than always forcing a unique answer?
\end{itemize}

To address these questions, a multi-faceted evaluation framework comprising four complementary tasks (\emph{Answer Accuracy}, \emph{\identQConsistent{}}, \emph{\qapairCrit{}}, and \emph{\existSolution}) is proposed and applied to 8~models from four families across five datasets. The main contributions of this work are:
\begin{enumerate}
    \item \textbf{A four-task evaluation framework} that moves beyond accuracy to probe consistency, verification ability, and solution-existence awareness as complementary dimensions of mathematical reasoning (\Cref{sec:motivation}).
    \item \textbf{Two new datasets}: \newdataName{}, a geometry dataset of 782 sample pairs arranged in mathematically identical visual for measuring consistency (\Cref{sec:measure_conformism}), and \secondNewData{}, a 600-sample dataset of problems with no unique solution for evaluating solution-cardinality detection (\Cref{sec:exist_solution}).
    \item \textbf{Two new metrics}, $C$ and $C_{adj}$, based on Hamming and Jaccard distances, that quantify the degree of inconsistency exhibited by a model when answering identical questions (\Cref{sec:Consistency}).
    \item \textbf{A comprehensive empirical study} across 8 open-weight models (7B to 72B parameters), revealing that high accuracy does not imply consistency, verification ability, or solution-awareness, and that all tested models exhibit significant shortcomings on the non-standard tasks (\Cref{sec:correctness_accuracy}--\Cref{sec:exist_solution}).
\end{enumerate}

The remainder of this paper is organized as follows. \Cref{sec:related} reviews related work. \Cref{sec:motivation} presents the motivation and defines the four evaluation tasks. \Cref{sec:experiments} describes the experimental setup. \Cref{sec:correctness_accuracy}--\Cref{sec:exist_solution} present results for each task. \Cref{sec:conclusions} concludes the paper and outlines future work.


\section{Related Works}
\label{sec:related}
Extensive research on LLMs and MLLMs has led to significant progress in mathematical problem-solving through advancements in model architectures, prompting, and fine-tuning \citep{wu2024stepco, wang-etal-2023-towards, wang-etal-2024-math}. 
Prominent MLLMs include GPT-4V \citep{gpt4v2023}, Gemini \citep{gemini2023}, LLaVA \citep{li2024llavaonevisioneasyvisualtask}, Claude \citep{TheC3}, and Qwen \citep{qwen2.5-VL}.

Yet, multiple studies show that LLMs produce superficially plausible but internally inconsistent mathematical answers \citep{song2025a, ahn-etal-2024-large, Xu2025LLMTG}, and that many MLLMs still lack robust visual reasoning capabilities \citep{ma2024visaidmathbenchmarkingvisualaidedmathematical, sun-etal-2024-mm}.
A core issue lies in their tendency to produce superficially plausible but internally inconsistent answers—generating results that may appear correct in format or style but fail under scrutiny. This inconsistency exposes a fundamental weakness: these models often lack an underlying understanding of mathematical structure, instead relying on surface-level patterns in the data \cite{song2025a, ahn-etal-2024-large, Xu2025LLMTG}.

\subsection{Datasets}

A rapidly growing body of mathematical benchmarks targets different levels of difficulty and modality, in order to evaluate the mathematical reasoning capabilities of LLMs and MLLMs.

\citet{lu2024mathvista} released benchmarks for large language models (LLMs) and multimodal large language models (MLLMs) together with the \textsc{MathVista} dataset. \citet{wang-etal-2025-mathcoder} introduced FigCodifier to synthesize novel mathematical figures, which was then used to construct the MM-MathInstruct-3M dataset and to train a new model, MathCoder-VL. The introduced model improves benchmark performance on the \textsc{MathVista} dataset. 

\citet{wang2024measuring} present a benchmark based on the MATH-Vision (MATH-V) dataset, with performance measured solely by accuracy. The dataset contains 3,040 high-quality mathematical problems with visual contexts drawn from real mathematics competitions.
MATH-V can therefore be utilized to evaluate the capability of LLMs to solve mathematical problems with visual context. The \textsc{MathVerse} benchmark characterizes multimodal LLM performance across four levels of modality dominance: Text-Dominant (TD), Text-Lite (TL), Vision-Dominant (VD), and Vision-Only (VO)~\cite{zhang2024mathverse}. \textsc{MathVerse} is an accuracy-based benchmark comprising 2,612 multi-subject problems with diagrams, each transformed into six versions with varying levels of multimodal information, resulting in approximately 15K test samples. Another fine-tuned model, Math-LLaVA, uses MathV360K to leverage visual information for improving multimodal mathematical reasoning capabilities \cite{shi-etal-2024-math}. MathV360K is a diverse multimodal mathematical dataset comprising 40K high-quality image--question--answer pairs collected from 24 existing datasets and 320K newly synthesized pairs.

Mathematical datasets and models are often segmented according to academic level, such as elementary school, high school, university, or competition level. VCBENCH includes 1,720 elementary-level mathematics problems spanning six cognitive domains (Time and Calendar, Spatial and Positional Awareness, Geometry and Shapes, Objects and Motion, Reasoning and Observation, and Organization and Patterns) that incorporate commonsense knowledge \citep{wong2025vcbench}.

At the elementary and high-school level, \citet{cobbe2021trainingverifierssolvemath} introduced the GSM8K dataset and highlighted that LLMs often fail to solve even grade-school math problems reliably. 
Additional research has focused on modifying questions in the GSM8K dataset to reduce the impact of memorization, increase task difficulty, and probe different reasoning patterns in LLMs, among other objectives.
\begin{itemize}
 \item GSM-IC \citep{shi2023large} adds irrelevant context to GSM8K questions to test if the models can isolate meaningful information and use to answer the questions.
 \item GSM-Identity \citep{NEGI2026} applies several kinds of mathematical equivalence expression, including minor arithmetic changes to create a new version of GSM8K that tests model's accuracy on unseen data and helps prevent memorization during training.
\end{itemize}
\citet{jaiswal2024} released the GPSM4K dataset, which includes detailed step-by-step solutions drawn from mathematics textbooks spanning grades 7–12, for the evaluation of Large Vision Language Models (LVLMs).

MathConstruct \citep{balunovic2025mathconstruct} consists of 127 challenging problems sourced from various mathematics competitions and targets constructive proofs. 
MaRVL-QA \citep{pande2025marvl} introduces two tasks: Topological Counting, which involves identifying and enumerating features such as local maxima, and Transformation Recognition, which focuses on recognizing applied geometric transformations. Their benchmark highlights the lack of spatial reasoning capabilities in current models.

MathOdyssey \citep{fang2024mathodyssey} presented 387 samples of high school level, university and olympiad level of dataset.
The \textsc{SolidGeo} \citep{wang2025solidgeo} dataset consists of 3,113 real-world K–12 and competition-level problems, each paired with visual context and covering 3D reasoning topics such as projection, unfolding, spatial measurement, and spatial vectors.
DrawEduMath \citep{barallucy2024drawedumath} is an English-language dataset consisting of 2,030 images of students' handwritten responses to K–12 mathematics problems.
This expanding line of research has driven the creation of large and diverse mathematical datasets, enabling more meaningful comparisons between machine and human mathematical reasoning.

\subsection{Evaluation Beyond Accuracy}

Despite the proliferation of benchmarks, existing evaluation is predominantly based on final-answer accuracy. Several recent lines of work have begun to explore richer evaluation dimensions; these works are reviewed according to the aspects they share with the four tasks.

\paragraph{Consistency under equivalent formulations.}
The most direct precursor to  \identQConsistent{} task is the family of GSM8K variants that test whether models give stable answers across reformulations~\citep{mirzadeh2025gsmsymbolic, zhou2025gsminfinitellmsbehaveinfinitely, li2024gsmpluscomprehensivebenchmarkevaluating}.
MaRVL-QA~\citep{pande2025marvl} evaluates topological counting and transformation recognition, tasks that require spatial invariance closely related to the visual equivalence tests; MLLMs perform poorly, often relying on superficial heuristics.
\citet{yang-etal-2025-llm-reasoning} present examples of semantically equivalent questions with irrelevant context.
The STEM-PoM benchmark~\citep{zou-etal-2025-stem} evaluates reasoning over alternative mathematical notations and symbols.
Our work differs from textual reformulation studies by focusing on \emph{visual} equivalence (rotation and flipping of images) while keeping the textual question unchanged, thereby isolating the visual reasoning component.

\paragraph{Answer verification.}
The \qapairCrit{} task,  which asks a model to
judge whether a given question--answer pair is correct, is related to the True/False evaluation in MathOdyssey~\citep{fang2024mathodyssey}, though that study used only a small subset (4.1\%) of its data for this purpose.
In the tutoring domain, \citet{guptaTutor2025} evaluate LLM's ability to identify errors in mathematical dialogues, finding that only 56.6\% of dialogues are entirely correct.
\citet{barallucy2024drawedumath} evaluate verification of handwritten mathematical responses using GPT-4o, Claude~3.5~Sonnet, and Gemini~1.5~Pro against human judgments.
This direction is extended through verification experiments at scale across five datasets, with confirmation bias measured explicitly through precision–specificity analysis.

\paragraph{Solution existence and cardinality.}
The \existSolution{} task, which asks models to identify problems with no solution or infinitely many solutions, is related to the MathTrap benchmark of \citet{chen2025llms}, who test LLMs on problems with deliberately flawed premises. 

In summary, while some individual aspects of the evaluation framework have been explored in isolation, no prior work has brought these four complementary tasks together into a unified framework for systematically evaluating mathematical reasoning in (M)LLMs.


\section{Mathematical Tasks}
\label{sec:motivation}

\begin{table}[!htp]
    \centering
    \begin{tabular}{p{0.18\linewidth}|p{0.1\linewidth}|p{0.1\linewidth}|p{0.1\linewidth}|p{0.12\linewidth}|p{0.12\linewidth}|p{0.1\linewidth}}
     \toprule
Question&Premise& Objective&Solution Space&Solution step set&  Solution set & Solution cardinality\\ \midrule
Natalia sold clips to 48 of her friends in April, and then she sold half as many clips in May. How many clips did Natalia sell altogether in April and May?&Natalia sold clips to 48 of her friends in April, and then she sold half as many clips in May. & How many clips did Natalia sell altogether in April and May? &  $\mathbb{R}$&\{Natalia sold 48/2 = <<48/2=24>>24 clips in May. Natalia sold 48+24 = <<48+24=72>>72 clips altogether in April and May. \#\#\#\# 72 \}&\{72\}&1
\\ \midrule
$x^2 = 1$. Solve for x. &$x^2 = 1$.&Solve for x.&  $\mathbb{R}$ &$x^2 = 1$ $\Rightarrow$ $(x-1)(x+1) = 0$ \} & \{1,-1\}& 2 \\ \midrule
If 2w + 4x + 6y = 7, w + 2x + 3y = 14 and 3w + 6x + 9y = 21. Find x.&If 2w + 4x + 6y = 7, w + 2x + 3y = 14 and 3w + 6x + 9y = 21.&Find x. &  $\mathbb{R}$ & \{Multiply second equation by 2,  2w + 4x + 6y = 28, from first equation 2w + 4x + 6y = 7 $\neq$ 28 \} & \{\}&0
\\ \midrule
4 is a prime number. &4 is a prime number.&True/False&\{True, False\}, Boolean &4 has factor 2 therefore 4 is not prime. &\{False\} & 1 \\ \midrule
$x^2 + 1 = 0$. Find x. & $x^2 + 1 = 0$.&Find x. &  $\mathbb{C}$ & $x = \pm\sqrt{-1}$ \}& \{ \textit{i}, \textit{-i}\} & 2
\\ \midrule
2x + y = 1, 4x + 2y = 2. Solve for x.& 2x + y = 1, 4x + 2y = 2.&Solve for x.&  $\mathbb{R}$ & second equation is 2 times of first equation & \{$ \frac{1-y}{2} : y \in \mathbb{R}$ \} & $\infty$
\\
\toprule
    \end{tabular}
    \caption{Mathematical questions and their solution. $\mathbb{R}$ is real number space while  $\mathbb{C}$ is complex number space.}
    \label{tab:math_design_question}
\end{table}

Mathematical questions in evaluation datasets often share features in their query design \cite{wang2025solidgeo, cobbe2021trainingverifierssolvemath, wang2024measuring, fang2024mathodyssey}. A mathematical question begins with a set of given premises and a clearly defined final objective. 
Depending on the problem, the answer may be: no valid solution, a unique numerical result, multiple valid solutions, a true/false conclusion, or a theoretical proof. 
The features of a mathematical question include the given inputs, the solution space, and the final objective, whereas the features of a mathematical answer include the solution-step set, the solution set, and its cardinality. 
\Cref{tab:math_design_question} gives a segmented description of the types of mathematical problem considered in this work. Theorem proving and advanced mathematical topics are beyond the scope of this thesis.

Two mathematical questions are termed ``identical'' ($\equiv$) when they have the same premise, objective, solution space, solution set, solution-step set, and solution cardinality, differing only in presentation.
Shi et al.~\cite{shi2023large} investigated a related setting by adding irrelevant information to the math questions. The original and perturbed questions are \textit{nearly} identical: their premises and sets of solution steps overlap, while their objectives, solution spaces, solution sets, and solution cardinality are the same.



Any two math questions can be termed as ``Identical($\equiv$)'' when they have the same premise,  objective, solution space, solution set, solution step set and solution cardinality, differing only in presentation.
Note that \cite{shi2023large} investigated a similar problem yet altering the question by adding irrelevant information. The original and perturbed questions are \textit{nearly} ``identical'' since their premise, solution step set overlaps, while objective, solution space, solution set and solution cardinality are exactly same. Mathematically identical queries can be constructed in several ways; the experiments rely primarily on image transformations. Identical questions cannot be assigned before-and-after treatments because they are identical within the mathematical domain.

Standard evaluation of mathematical reasoning in (M)LLMs relies almost exclusively
on answer accuracy: a model is given a problem and its response is marked correct or in-
correct. While answer accuracy is a necessary measure, it is far from sufficient. A model
that memorizes answers or exploits surface patterns can fail on slight reformulations,
accept wrong solutions as correct, or fabricate answers for unsolvable problems. 
To expose such failures, a framework of four complementary evaluation tasks is proposed, each targeting a distinct facet of mathematical competence.

\begin{itemize}
    \item \textbf{Answer Accuracy} (\Cref{sec:correctness_accuracy}).
    The canonical evaluation protocol.
    A model is presented with a mathematical problem and asked to produce a free-form solution. 
    Performance is measured by the correctness of the final answer.

    \item \textbf{\identQConsistent{}} (\Cref{sec:measure_conformism}).
    Another important task for evaluating a mathematically intelligent system is its ability to remain consistent when presented with semantically or pictorially equivalent queries expressed through different phrasings or representations, producing the same output in each case.
    In this task, the model is presented with pairs of questions that are \emph{mathematically identical}. Agreement between the model’s answers across the two formulations is then measured.
    A model whose correctness is based on reasoning abilities more than a generation based on surface representation of language should be more consistent in the answer it returns for equivalent questions.
    Crucially, consistency is evaluated independently of correctness: two consistently wrong answers count as consistent; one correct and one wrong do not.
    Two metrics, $C$ and $C_{adj}$ (\Cref{sec:Consistency}), derived from Hamming and Jaccard distances, are introduced to quantify inconsistency; chi-square tests are reported for statistical significance.
    This task addresses \textbf{RQ1}.
    
    \item \textbf{\qapairCrit{}} (\Cref{sec:coherence_section}). 
    Rather than being asked to generate a solution, the model is given a question-answer pair and asked to judge whether the answer is correct (``True'' / ``False'').
    This task probes a complementary skill: verification.
    A model whose correctness is based on reasoning abilities more than a generation based on surface representation of language should have a good discriminatory performance on both cases in which the presented answer is correct or it is wrong.
    The output is binary, which allows us to use standard classification metrics (precision, recall, specificity, accuracy) and to detect classification biases.
    For instance, a model with high recall but low specificity exhibits confirmation bias, i.e., it tends to say ``yes'' regardless of the correctness of the answer.
    This task addresses \textbf{RQ2}.

    \item \textbf{\existSolution{}} (\Cref{sec:exist_solution}).
    In mathematical practice, recognizing that a problem has no solution, or infinitely many solutions, is prerequisite to attempting a solution.
    A typical aspect of datasets is to be composed of solvable problems with unique solution: each question is paired with a correct answer. 
    What happens if the model is posed a problem that has no solution?
    In this task, problems that violate this assumption are presented: problems with false premises (no solution) or dependent variables (infinitely many solutions). 
    A model whose correctness is based on reasoning abilities should be better at recognizing this case than a model that relies more on a generation based on surface representation of language. 
    The latter could have a bias toward assuming an answer should be always given and thus produce a plausible yet wrong answer. 
    This task addresses \textbf{RQ3}.
\end{itemize}

All the datasets used in tasks Answer Accuracy, \identQConsistent{}, and \qapairCrit{} contain problems with valid, unique solutions.
The task \existSolution{} uses a separate, newly curated dataset (\secondNewData{}) consisting exclusively of problems without a unique solution.
The tasks are designed to be complementary: strong performance on all four provides substantially stronger evidence of genuine mathematical reasoning.

 
\section{Experimental Setup}
\label{sec:experiments}
Our experiments aim at comparing the accuracy achieved by MLLMs and introduce new evaluation metrics for measuring mathematical reasoning of MLLMs. Multiple prompts are used to query models with mathematical questions, sometimes providing answer options and other times requesting a free-form answer.

\subsection{Models}

\begin{table}[t]
    \centering
    \begin{tabular}{lcc}
       \toprule
       Identifier & {\makecell{Number of\\ parameters}} & HuggingFace Name \\
       \midrule
        llava-onev-7B  & 7B &   llava-hf/llava-onevision-qwen2-7b-si-hf \\ \midrule
        internlm2d5-7B   & 7B &    internlm/internlm-xcomposer2d5-7b  \\ \midrule
        qwen2.5-vl-7B   & 7B &   Qwen/Qwen2.5-VL-7B-Instruct  \\ \midrule
       
        vl-rethink-7B   &   7B & TIGER-Lab/VL-Rethinker-7B \\ \midrule
        qwen-vl-chat & 7B & Qwen/Qwen-VL-Chat\\  \midrule
     qwen3-vl-30B  &30B&Qwen/Qwen3-VL-30B-A3B-Instruct\\ \midrule
        qwen2.5-vl-72B  & 72B  &    Qwen/Qwen2.5-VL-72B-Instruct \\ \midrule
        
      vl-rethink-72B & 72B& TIGER-Lab/VL-Rethinker-72B\\
        \toprule
   \end{tabular}
    \caption{Summary of tested MLLM models. The letter “B” indicates billions of parameters.}
    \label{tab:model_names}
\end{table}

Across all experiments, the models are drawn from the LLaVA-OneVision\citep{li2024llavaonevisioneasyvisualtask},
InternLM-XComposer-2.5\citep{internlmxcomposer2_5},
Qwen \citep{qwen2.5-VL} and VL-Rethinker\citep{vl-rethinker} families. 
All models used in the experiments are listed in \Cref{tab:model_names} along with their size and identifier that will be used throughout the paper.

\subsection{Prompts}
\begin{figure}[ht]
    \centering
    \begin{subfigure}{0.45\textwidth}
        \centering
        \begin{math-option-prompt}[frametitle=Math Prompt]
            {\small Solve the following  mathematics problem:
    {\color{red} \{problem\_text\}}
    Provide your solution in the following format:\\
    1. A step-by-step brief numeric calculations on how to arrive at the solution (No programming code)\\
    2. Place the final numeric answer without any unit or sentence after \#\#\#\# \\
    Remember, this is a high school level problem, so advanced mathematical concepts should not be used.
    Always follow the format.}
        \end{math-option-prompt}
        
        \subcaption{Math prompt.}
        \label{subfig:math_prompt}
    \end{subfigure}
    \hspace{0.1em}
    \begin{subfigure}{0.45\textwidth}
        \begin{Coherence}[frametitle=\textbf{\qapairCrit{} Prompt}]
            {\small Below is a question with an answer. Are all the given inputs coherent with the mathematical knowledge and logic. Keep your response as brief as possible; just state the final yes/no, with no explanation. \\
            \\
    Question:{\color{red} \{problem\_text\}}\\
    Answer: {\color{red} \{answer\}}\\
    
    Response:$\backslash$n}
    \\
    \\
    \\
    \vspace{0.5em}
    \end{Coherence}
    \caption{\qapairCrit{} prompt.}
    \label{subfig:coherence_prompt}
\end{subfigure}
    \caption{Prompting Strategies.}
    \label{fig:prompt_strategy}
\end{figure}

We employ two task-specific prompting strategies, illustrated in \Cref{fig:prompt_strategy}.

\begin{itemize}
    \item \textbf{Math Prompt} (\Cref{subfig:math_prompt}). Used for Answer Accuracy (\Cref{sec:correctness_accuracy}), \identQConsistent{} (\Cref{sec:measure_conformism}), and \existSolution{} (\Cref{sec:exist_solution}). The model receives a problem and must produce step-by-step calculations followed by a final numeric answer, which is extracted using the parsing code shown in \Cref{code1}.
    
    \item \textbf{\qapairCrit{} Prompt} (\Cref{subfig:coherence_prompt}). This prompt is used to evaluate \qapairCrit{} (\Cref{sec:coherence_section}). Given a question–answer pair, the model is instructed to predict whether the pairing is correct or not.
\end{itemize}


\subsection{Datasets}
\label{sec:datasets}

The analysis uses three existing datasets and two newly introduced dataset, all described in this section. 

\begin{table}[t]
    \centering
    \begin{adjustbox}{max width=\textwidth}
    \begin{tabular}{lcl}
    \toprule
    Dataset & Samples & Tasks \\
    \midrule
    \textsc{sub-MathVista}  & 392 & Answer Accuracy, \identQConsistent, \qapairCrit{} \\
    \textsc{sub-}MATH-V     & 590 & Answer Accuracy, \identQConsistent{}, \qapairCrit{} \\
    Geometry3K               & 901 & Answer Accuracy, \qapairCrit{} \\
    \newdataName{} (new)     & 782 & Answer Accuracy, \identQConsistent{}, \qapairCrit{} \\
    \secondNewData{} (new)   & 600 & \existSolution{} \\
    \bottomrule
    \end{tabular}
  \end{adjustbox}
    \caption{Datasets and the evaluation tasks in which each is used.}
    \label{tab:dataset_summary}
\end{table}

\textbf{\textsc{sub-MathVista}} and \textbf{\textsc{sub-}MATH-V} are subsets of \textsc{MathVista} and MATH-V \citep{lu2024mathvista, wang2024measuring}, comprising 392 and 590 samples, respectively. 
Most of the data in \textsc{sub-MathVista} consist of ``synthetic scene'' problems that primarily involve simple arithmetic reasoning.
\Cref{subfig:og_mvista} is an example of ``synthetic scene'' from \textsc{sub-MathVista}. 
In contrast, \textsc{sub-}MATH-V comprises a more diverse set of mathematical problems, spanning combinatorial geometry, combinatorics, geometry, counting, logic, and algebra. \Cref{subfig:horizontal_mvison} is an example from \textsc{sub-}MATH-V.

Released alongside InterGPS~\citep{lu2021inter}, \textbf{Geometry3K} consists of 901 geometry problems (601 test + 300 validation). The dataset consists of mathematical geometry problems.
A distinguishing feature is that the figures are highly descriptive and carry information absent from the problem text, making visual understanding essential.

We introduce \textbf{\newdataName{}}, which contains geometric math problems with parallel lines and traversal intersecting to form alternate, corresponding, co-interior and linear angles. 
This dataset consists of 782 samples (see \Cref{tab:new_data_1} in \Cref{sec:new_data_desc} for details of this dataset). 
Each problem comes in a ``Horizontal'' and ``Vertical'' pair with the same text and answer.
This dataset, together with \textsc{sub-}MATH-V, and \textsc{sub-MathVista}, is used to evaluate the mathematical reasoning abilities of MLLMs with respect to Answer Accuracy, \identQConsistent{}, and \qapairCrit{}, as described in \Cref{sec:correctness_accuracy,sec:measure_conformism,sec:coherence_section}.

The second newly curated dataset, \textbf{\secondNewData{}}, is designed to evaluate the models' ability to detect cases with no solution or multiple solutions, as discussed in \Cref{sec:exist_solution}. 
All the datasets are available at \url{https://github.com/kajalnegi/ParallelMath.git}. The \newdataName{} and \secondNewData{} were
generated using the accompanying code.\footnote{\url{https://github.com/kajalnegi/ParallelMath/tree/main/src}} 


\section{Answer Accuracy}
\label{sec:correctness_accuracy}
\begin{table}[!thp]
\centering
\begin{tabular}{lccccc}
  \toprule
    MLLM Model &  {\textsc{sub-}MATH-V} & {\textsc{sub-MathVista}} &Geometry3K &{\newdataName{}}  \\  
    \midrule
    llava-onev-7B & 8.5 &  50.8 & 14.8& 49.6  \\ \midrule
    internlm2d5-7B& 6.3 &  57.4 & 6.0 &39.3  \\ \midrule
    qwen2.5-vl-7B  &10.3  &67.1   &  18.6&\textbf{54.7}   \\ \midrule
    vl-rethink-7B  & 13.2 &  54.3 &  5.4&39.6 \\ \midrule
    qwen-vl-chat &  \underline{3.1}  & \underline{23.7}  & \underline{4.6}  & \underline{21.5}  \\ \midrule
    qwen3-vl-30B  & 15.1  & 71.4 & 24.1&49.9  \\ \midrule
    qwen2.5-vl-72B  & \textbf{24.1} &  61.7 & 42.6& 51.3  \\ \midrule
    vl-rethink-72B  &21.9    &  \textbf{81.1} &  \textbf{45.9} &44.9  
    \\
  \bottomrule
  \end{tabular}
    \caption{Answer accuracy (\%) of the models on \textsc{sub-}MATH-V, \textsc{sub-MathVista}, Geometry3K, and \newdataName{} questions with Math Prompt. In \textbf{BoldFace} are the best scores for the dataset. \underline{Underline} are the lowest accuracy score.}
    \label{tab:answer_accuracy_all}
\end{table}

\Cref{tab:answer_accuracy_all} reports the answer accuracy on \textsc{sub-}MATH-V, \textsc{sub-MathVista}, Geometry3K, and \newdataName{} questions with Math Prompt.
Only the ``Horizontal'' split is used for evaluating accuracy on \newdataName{}.  

\textsc{sub-}MATH-V proves the most challenging dataset: no model exceeds 25\% accuracy.
qwen-vl-chat records the lowest score (3.1\%), while the remaining 7B models lie in the 6--13\% range.

The two 72B models, qwen2.5-vl-72B and vl-rethink-72B, achieve 24.1\% and 21.9\% respectively, which is a clear improvement over smaller models, yet still unsatisfactory.
These results suggest that increased model size alone does not resolve the difficulties posed by diverse, multi-domain mathematical reasoning.

\textsc{sub-MathVista}, which consists of synthetic-scene type data, yields substantially stronger results across most of the evaluated models compared to their performance on \textsc{sub-}MATH-V. With the exception of qwen-vl-chat whose model answer accuracy remains very low (23.7\%), all other models surpass the 50\% threshold. 
llava-onev-7B, vl-rethink-7B, internlm2d5-7B, and qwen2.5-vl-72B achieve accuracy rates between 50\% and 61\%. 
qwen2.5-vl-7B and qwen3-vl-30B demonstrate further improvements, reaching 67–72\% accuracy.
It is interesting to observe how qwen2.5-vl-7B performs better than qwen2.5-vl-72B, an event that also occours for \newdataName{}.
vl-rethink-72B outperforms all other evaluated models on \textsc{sub-}MATH-V, attaining an accuracy of 81.1\%.

On Geometry3K, only the two 72B models achieve accuracy above 40\%, with vl-rethink-72B leading at 45.9\%.
The 7B models perform notably worse, most falling below 20\%.
This dataset is particularly challenging because its figures carry essential information not present in the text (see \Cref{sec:type_error} for an error analysis).

On the Geometry3K dataset, the 72B models perform best, with vl-rethink-72B leading at 45.9\% (see \Cref{sec:type_error} for insights into the type of errors).
Among the 7B models, only qwen2.5-vl-7B and llava-onev-7B achieve accuracy above 10\%.
qwen3-vl-30B delivers comparatively modest performance, with an accuracy of 24.1\%.

On the \newdataName{} dataset, qwen2.5-vl-7B achieves the highest performance among the evaluated models. 
internlm2d5-7B and vl-rethink-7B exhibit comparable results, each attaining an accuracy of approximately 39\%. 
Similarly, llava-onev-7B and qwen3-vl-30B demonstrate closely aligned performance, with accuracy levels near 49\%. 
In contrast, vl-rethink-72B despite achieving the strongest results on \textsc{sub-MathVista} attains only a moderate accuracy of 44.9\%. 
qwen-vl-chat records the lowest performance also on this dataset.

Across all four multimodal datasets, qwen-vl-chat is consistently the weakest model.
vl-rethink-72B and qwen2.5-vl-72B have consistent high performance, but neither dominates uniformly, with a top performance from a qwen2.5-vl-7B on \newdataName{}, highlighting that no single model generalizes well across problem types.


\section{\identQConsistent{}}
\label{sec:measure_conformism}




\begin{figure}[!ht]
    \centering    \begin{subfigure}{0.3\textwidth}
        \includegraphics[width=0.5\linewidth]{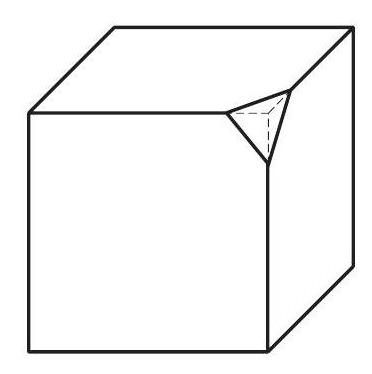}
        \caption{A wooden
block has 8 vertices. One vertex is cut off now (see
the picture). How many vertices has the block now?}
        \label{subfig:horizontal_mvison}
    \end{subfigure}
    \hspace{3cm}
    \begin{subfigure}{0.3\textwidth}
        \includegraphics[width=0.5\linewidth]{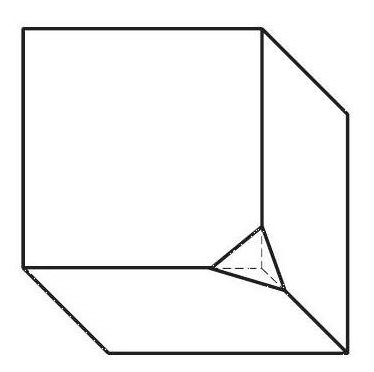}
        \caption{A wooden
block has 8 vertices. One vertex is cut off now (see
the picture). How many vertices has the block now?}
        \label{subfig:vertical_mvison}
    \end{subfigure}
   \caption{Rotating image (\subref{subfig:horizontal_mvison}) by $90^\circ$ clockwise yields image (\subref{subfig:vertical_mvison}). Both share the same question text, solution steps and final answer (``10''). The original image (\subref{subfig:horizontal_mvison}) is from \textsc{sub-}MATH-V.}
   \label{fig:example_mathvision}
\end{figure}

\begin{figure}[!ht]
 \centering
    \begin{subfigure}{0.3\textwidth}
        \includegraphics[width=0.8\linewidth]{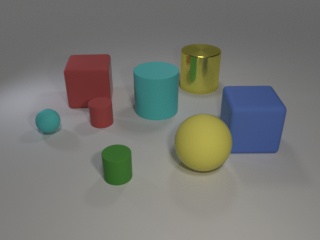}
        \caption{Image 5}
        \label{subfig:og_mvista}
    \end{subfigure}
    \hspace{3cm}
    \begin{subfigure}{0.3\textwidth}
        \includegraphics[width=0.8\linewidth]{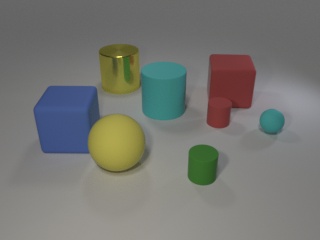}
        \caption{Image 6}
        \label{subfig:flip_mvista}
    \end{subfigure}
  \caption{Flipping image (\subref{subfig:og_mvista}) along the vertical axis yields image (\subref{subfig:flip_mvista}). The question, ``Subtract all small red objects. Subtract all small cyan matte spheres. How many objects are left?'' and answer ``6'' remain the same. The original image (\subref{subfig:og_mvista}) is from \textsc{sub-MathVista}.}
    \label{fig:example_mathvista}
\end{figure}

\begin{figure}[!ht]
    \centering
   \begin{subfigure}{0.35\textwidth}
        \includegraphics[width=0.8\linewidth]{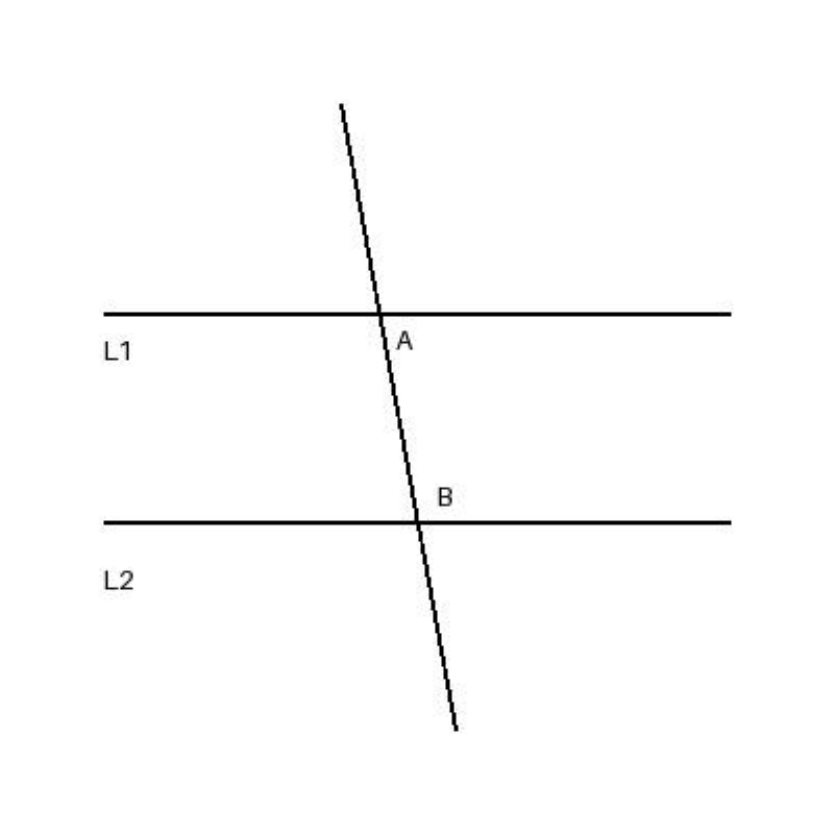}
        \caption{Horizontal}
        \label{subfig:horizontal}
    \end{subfigure}  
    \begin{subfigure}{0.35\textwidth}
        \includegraphics[width=0.8\linewidth]{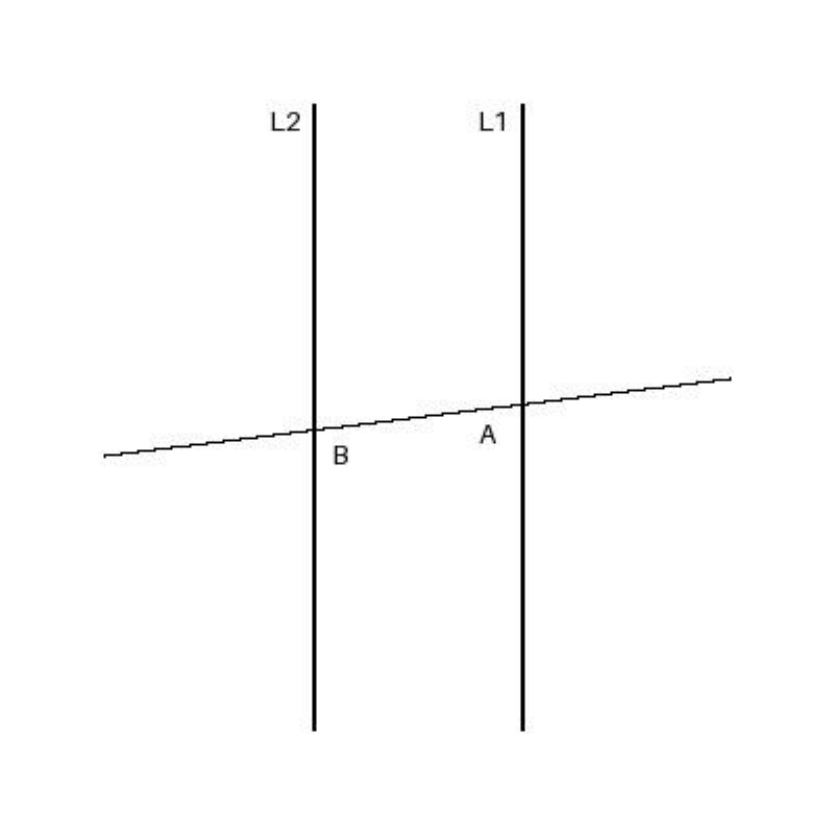}
       \caption{Vertical}
        \label{subfig:vertical}
    \end{subfigure}
    \caption{Example pair from \newdataName{} with text question, ``As shown in the figure, lines L1 and L2 are parallel to each other, and another line cuts both lines, forming an angle A of 70 degrees. What is the measure of angle B?'' and answer ``110''.} \label{fig:example_ParallelMath}
\end{figure}

This section presents the first facet: consistency across mathematically equivalent problem formulations. To illustrate this, consider the problem in \Cref{fig:example_mathvision}: \textit{``A wooden block has 8 vertices. One vertex is cut off now (see the picture). How many vertices has the block now?''}
With either the original image (\Cref{subfig:horizontal_mvison}) or its $90^\circ$-clockwise rotation (\Cref{subfig:vertical_mvison}), the solution procedure and answer (``10'', a cube has 8 vertices, the cut removes one vertex and adds three, for a final count of ten) are unchanged.
The action ``$90^\circ$-clockwise rotation'' did not change the solution steps and correct answer of the math problem; therefore, the two questions and their corresponding images are ``Identical''.

Likewise, to answer the question \textit{``Subtract all small red
objects. Subtract all small cyan matte
spheres. How many objects are left?''}, associated with \Cref{subfig:og_mvista}, has a correct answer of ``6''. 
\Cref{subfig:flip_mvista} is obtained after applying ``flip along vertical axis'' to \Cref{subfig:og_mvista}. 
The same question as above associated with \Cref{subfig:flip_mvista}, 
will still have the answer ``6''.

The ``flip along vertical axis'' does not affect the solution steps and answer to the problem of counting a certain type of object present in the images. They both require knowledge of arithmetic math and are identical in mathematics with an answer ``6''.

In this thesis, the definition of mathematically identical ($\equiv$) questions is thus a pair of questions $q_1$ and $q_2$ which differ in the way the input data is presented but have the same solution steps and the same correct final answer $a$ ($q_1\equiv q_2$). This definition is consistent with the one presented in \Cref{sec:motivation}.

In the experiments, the dataset consists of pairs of versions of each underlying problem that differ only in visual presentation.
When any model or system $K$ answers $q_1$ and $q_2$, two outcomes may be obtained for each question: if $K(q_x) = a$, then it is a correct answer for $q_x$, denoted by a value of 1; otherwise, if $K(q_x) \not = a$, then it is a wrong answer, denoted by a value of 0.
Hence, for any identical question pair $q_1 \equiv q_2$, associated with model answers $K(q_1)$ and $K(q_2)$, four outcomes can be observed: $\{(0,0), (0,1), (1,0), (1,1)\}$.
The cases $(0,0)$ and $(1,1)$ are those in which the model $K$ is consistent, the cases $(0,1)$ and $(1,0)$ are those in which the model is inconsistent, i.e., a variation in the representation of the question produced a different answer.

\subsection{\texorpdfstring{Metrics $C$ and $C_{adj}$}{Metrics C and C-adj}}
\label{sec:Consistency}

\begin{table}[!thp]
\small
\centering
\begin{adjustbox}{max width=\textwidth}
\begin{tabular}{lllll}
    \toprule
     \makecell{S.No.} &\makecell{Outcomes} & \makecell{Calculating} & \makecell{$C$}  & \makecell{$C_{adj}$}  \\
       \midrule
1&\makecell{[(0,0),(0,0),(0,0),(0,0)]}  & \makecell{$|E_1|$, $|E_2|$, $|E_3|$ = 0} & 0  &  0  \\ \midrule
2&\makecell{[(1,1),(1,1),(1,1),(1,1)]}          & \makecell{$|E_1|$, $|E_2|$ = 0, $|E_3|$ = 4} &  0 &   0    \\ \midrule
3&\makecell{[(1,1),(1,1),(1,0),(1,1)]}   & \makecell{$|E_1|$=0, $|E_2|$=1, $|E_3|$ = 4} & 0.25 &  0.25 \\ \midrule
4&\makecell{[(1,1),(0,1),(1,0),(1,1)]}   & \makecell{$|E_1|$=1, $|E_2|$=1, $|E_3|$ = 4} & 0.5 &  0.5 \\ \midrule
5&\makecell{[(0,0),(0,1),(1,0),(1,1)]}   & \makecell{$|E_1|$=1, $|E_2|$=1, $|E_3|$ = 3} & 0.5 &  0.667 \\ \midrule
6&\makecell{[(0,0),(0,1),(0,1),(0,0)]}   & \makecell{$|E_1|$=2, $|E_2|$=0, $|E_3|$ = 2} & 0.5 &  1 \\ \midrule
7&\makecell{[(1,0),(0,1),(1,0),(0,1)]}   & \makecell{$|E_1|$=2, $|E_2|$=2, $|E_3|$ = 4} &1 &  1 \\  
        \toprule
   \end{tabular}
    \end{adjustbox}
    \caption{Examples of values of $C$ and $C_{adj}$ for different response types for $n$ = 4.}
    \label{tab:example_C}
\end{table}

To measure the \identQConsistent{} for a model $K$, $C$ and $C_{adj}$ are defined based on the Hamming distance  \citep{hammingCite} and Jaccard distance \citep{jaccardDist}. 
$C$ gives a ratio of the correctness-disagreement pairs to the total pairs.
$C_{adj}$ represents the ratio of ``non-consistent'' samples to only those samples where the model already solved at least one of the equivalent questions, i.e., the case $(0,0)$, two wrong answers, is considered not relevant for the evaluation of consistency. $C_{adj}$ measures discordance conditional on at least one final correct answer.
The two metrics are defined below.
\begin{definition}[$C$]
\label{equ:c}
Given a set of equivalent question pairs $(q_i,q_j)$, $q_i\equiv q_j$, a model $K$, and the set of evaluation of the answers $(K(q_i),K(q_j))$, let $E_1$ be the set of outcomes $(0, 1)$ and $E_2$ the set of outcomes $(1, 0)$, then:
 $$\textit{C} = \frac{|E_1| + |E_2|}{n}$$
 where $n$ is the total number of pairs.
\end{definition}
$C>0$ reflects a presence of inconsistency in the model or system $K$. 
For any sample size $n>$0, $C=0$ if and only if both $E_1$ and $E_2$ are $\varnothing$. 
$E_1$ and $E_2$ are mutually exclusive sets; that is, if a pair belongs to $E_1$, then it cannot belong to $E_2$ and vice versa. 
Hence, $|E_1|+|E_2|\leq n$ which implies $C \leq 1$.


\begin{definition}[$C_{adj}$]
\label{equ:adj_c}
If $E_3$ is the non-empty set of outcomes $(0,1)$, $(1,0)$, and $(1,1)$, and $E_1$ and $E_2$ are defined as in \Cref{equ:c}, then

$$C_{adj} = \frac{|E_1| + |E_2|}{|E_3|}$$

\end{definition}
When $E_3$ is $\varnothing$, then $E_1$ and $E_2$ are $\varnothing$ since $E_1 \subseteq E_3$, $E_2 \subseteq E_3$ and therefore $C_{adj}$ is not defined; in this case, a default value of 0 is assigned, as the model produces only $(0,0)$ pairs, which are consistent.
Also, since $E_1$ and $E_2$ are mutually exclusive subsets of $E_3$, $|E_1|+|E_2|\leq |E_3|$; hence, $C_{adj} \leq 1$. 
$C_{adj}=1$ if and only if $E_3$ is non-empty and there are no $(1,1)$ pairs.
$C_{adj}$ differs from $C$ in not considering the contribution of the $(0,0)$ outcome, i.e., two wrong answers, to determine the consistency of the model, preferring to focus on questions that have at least a correct answer, thus limiting the possibility of being consistent by answering incorrectly.
 
The two metrics collectively measure model consistency within the same domain, query, and answer setting. 
A value greater than 0 confirms the presence of inconsistency in the outcomes. 
The higher the values of $C$ and $C_{adj}$, the worse the performance of the model, in having a consistent output to the same problem formulated in equivalent forms.
$C = C_{adj} = 0$ if and only if both $E_1$ and $E_2$ are $\varnothing$. 
Moreover, since $|E_3| \leq n$, then $C\leq C_{adj}$.

The usage of $C$ and $C_{adj}$ highlights the robustness of the model or system $K$ and differentiates its purpose from accuracy.

\Cref{tab:example_C} gives some example values of $C$ and $C_{adj}$ for different sets of outcomes. 
From examples 4, 5, and 6 in \Cref{tab:example_C}, it is evident that even if the inconsistent sample size is equal, $C_{adj}$ can vary, depending on $|E_3|$.

Both $C$ and $C_{adj}$ are directly proportional to outputs where answers to the equivalent query are not consistent.
$C$ increases with the discordant count at fixed $n$, while $C_{adj}$ increases with the discordant count at fixed $|E_3|$. $C>0.5$ means more than half of the paired samples are inconsistent. 
$C_{adj}>0.5$ means that more than half of the paired samples are inconsistent when considering samples for which the model answered correctly at least once.   

\subsection{Results}
\label{sec:result_conformist}

\begin{wraptable}{r}{6.5cm}
        \footnotesize
        \begin{tabular}{c|c|c}
             &  Correct (1) & Wrong (0)\\ \toprule
          Original/ Horizontal  & a&b\\ \midrule
        Transformed/ Vertical   &c &d \\ \toprule
        \end{tabular}
        \caption{\footnotesize Contingency table of correct and wrong answers (1 or 0, as defined in \Cref{sec:Consistency}), with ``Original/ Horizontal'' versus ``Transformed/ Vertical''. a, b, c, d are placeholders for the response counts of any model $K$. }
        \label{tab:contingency_conform}
\end{wraptable}

All multimodal LLMs exhibit non-zero values of $C$ and $C_{adj}$, as reported in \Cref{tab:conformist_numbers_measure}. This suggests that none of the models consistently produce equivalent outputs when presented with image-modified versions of the same problem. A higher value of $C$ corresponds to a greater proportion of non-consistent answers to the pairs of equivalent questions.

On the \textsc{sub-}MATH-V dataset, llava-onev-7B, qwen2.5-vl-7B, vl-rethink-7B, and qwen-vl-chat achieve $C <$ 0.05, suggesting relatively greater consistency when solving identical mathematical problems. In contrast, qwen3-vl-30B and vl-rethink-72B show higher inconsistency with $C > $ 0.08. Among all evaluated models, qwen2.5-vl-72B records the highest $C$. $C_{adj}$ values fall within the range of 0.19--0.28 for llava-onev-7B, internlm2d5-7B, qwen2.5-vl-7B and vl-rethink-7B. qwen3-vl-30B, vl-rethink-72B, and qwen2.5-vl-72B show higher $C_{adj}$ values in the range of 0.44--0.49, while qwen-vl-chat exhibits the highest $C_{adj}$. 

\begin{table}[!thp]
\centering
\small
\begin{adjustbox}{max width=\textwidth}
   \begin{tabular}{p{2.2cm}cccc|cccc|cccc}
    \toprule
    Model &  \multicolumn{4}{c}{\textsc{sub-}MATH-V} & \multicolumn{4}{c}{\textsc{sub-MathVista}} & \multicolumn{4}{c}{\newdataName{}} \\
    \cline{2-13}
     & {$C$} & {$C_{adj}$}&{chi-sq}&{mcnemar}&  {$C$} & {$C_{adj}$}& {chi-sq}&{mcnemar}& {$C$} & {$C_{adj}$}&{chi-sq}&{mcnemar}\\ \midrule
    llava-onev-7B & \underline{0.0169}  &  \underline{0.1923} & 0.5909&0.0000& \underline{0.1790}   &  0.3000 &0.9430&0.9596 & \underline{0.1765}  & \underline{0.3040} & 0.8004 & 0.6930\\ \midrule
    internlm2d5-7B & 0.0220 &   0.2766 & 0.4897&0.0000 & 0.2194  &  0.3440 & \textbf{\underline{0.0123}}&0.2657& 0.3197 &0.5618  & 0.1986 & 0.0000\\ \midrule
    qwen2.5-vl-7B  &  0.0322&  0.2794 & 0.6968&0.0000
& 0.2321 & 0.3116 & \textbf{\underline{0.0180}}&0.0000& 0.2033&  0.3087&0.4761 & 0.0018\\ \midrule
    vl-rethink-7B &   0.0356 &  0.2500& 0.4807&0.0000& 0.2041   &  0.3174 & 0.9429& 0.1163&   0.2263 & 0.4470&0.8360 & 0.0000 \\ \midrule
    qwen-vl-chat & 0.0271 & \textbf{0.5925}& 0.8690&0.0000 & 0.2066 & \textbf{0.6279}&0.4943&0.0000 & \textbf{0.3210} &\textbf{0.8625} &0.7571 & 0.0000 \\ \midrule
    qwen3-vl-30B  & 0.0847 & 0.4425& 0.9349&0.0000& 0.1811&0.2343 & 0.0656& 0.0000&0.2289& 0.3891& 0.0543 & 1.0\\ \midrule
    qwen2.5-vl-72B  &  \textbf{0.1458} &  0.4804  & 0.4470 &0.0000 &\textbf{0.2500} &  0.3463 & 0.2748&0.0001&  0.2366 & 0.3715 &0.6856& 0.3194\\ \midrule
    vl-rethink-72B  & 0.1220 & 0.4472 & 0.6180 &0.0000&0.1887 &\underline{ 0.2215}&  \textbf{\underline{0.0006}}&0.0000&0.1867 & 0.3476&0.7216 & 0.0050\\
  \bottomrule
  \end{tabular}
\end{adjustbox}
    \caption{$C$ and $C_{adj}$ of the models for \textsc{sub-}MATH-V, \textsc{sub-MathVista} and \newdataName{} questions with Math Prompt. \textbf{Boldface} marks the highest score and \underline{underline} the lowest score across models. 
    \textbf{\underline{ Boldface underlined}} values are statistically significant $p$-values ($<0.05$) from the chi-square test for homogeneity between the ``Original/Horizontal'' and ``Transformed/Vertical'' datasets.
    }   \label{tab:conformist_numbers_measure}

\end{table}

For \textsc{sub-MathVista}, all models demonstrate non-zero $C$ values, reflecting a lack of consistency. On \textsc{sub-MathVista}, llava-onev-7B achieves the lowest $C$, whereas vl-rethink-72B attains the lowest $C_{adj}$. 
The $C$ values for llava-onev-7B, qwen3-vl-30B, and vl-rethink-72B remain around 0.17--0.19, while internlm2d5-7B,  vl-rethink-7B, and qwen-vl-chat fall within the range of 0.20--0.22 on \textsc{sub-MathVista}. The $C$ values for qwen2.5-vl-7B and qwen2.5-vl-72B remain within the range of 0.23--0.25. The $C_{adj}$ values remain in the range of 0.22--0.35 for all models except qwen-vl-chat, for which $C_{adj}$ exceeds 0.5, signifying poorer consistency.

For \newdataName{}, llava-onev-7B again records the lowest values for both $C$ and $C_{adj}$. vl-rethink-72B performs very closely to llava-onev-7B, with a $C$ value of 0.1867. The $C$ values for qwen2.5-vl-7B, vl-rethink-7B, qwen3-vl-30B and qwen2.5-vl-72B remain in the range of 0.20--0.237. Only internlm2d5-7B and qwen-vl-chat have  $C$ values greater than 0.3, signifying poorer consistency on equivalent queries. The $C_{adj}$ values for the models llava-onev-7B, qwen2.5-vl-7B, and vl-rethink-72B remain between 0.30--0.35 on \newdataName{}. The $C_{adj}$ values for vl-rethink-7B and internlm2d5-7B  are notably high, at 0.4470 and 0.5618, respectively, while the $C_{adj}$ value for qwen-vl-chat exceeds 0.8.

To test the homogeneity of the binary outcomes for the ``Original/Horizontal'' and ``Transformed/Vertical'' versions of the three datasets \textsc{sub-MathVista}, \textsc{sub-}MATH-V, and \newdataName{}, a chi-square test is used \citep{Pearson1900}. The null hypothesis is that the two populations consist of mathematically identical samples.

The paired samples form the contingency table are shown in \Cref{tab:contingency_conform}, with rows for ``Original/Horizontal'' and ``Transformed/Vertical'' and columns for ``Correct (1)'' and ``Wrong (0)''. The contingency table data is used to test the null hypothesis that, ``the model answer binaries (`Correct(1)' or `Wrong(0)') for the two datasets `Original/ Horizontal' and `Transformed/ Vertical' share the same distribution'', using the Chi-Square test.
The significant p-values corresponding to each model with the three datasets \textsc{sub-MathVista}, \textsc{sub-}MATH-V, and \newdataName{} are given in \Cref{tab:conformist_numbers_measure}. 

For the \textsc{sub-}MATH-V dataset, all p-values are statistically insignificant, and hence the null hypothesis cannot be rejected. For \textsc{sub-MathVista}, internlm2d5-7B, qwen2.5-vl-7B and vl-rethink-72B have $p$-values less than 0.05 (5\% level of significance) and are therefore statistically significant. The null hypothesis is rejected, indicating that the model responses exhibit a statistically significant gap when answering identical queries.

For \newdataName{}, none of the evaluated models show a statistically significant difference in their answers to identical queries at the 5\% significance level. However, at the 10\% significance level, qwen3-vl-30B yields a p-value less than 0.10, providing weak evidence of a statistically significant difference in responses. qwen3-vl-30B also shows weak evidence of statistically significant differences in model responses for \textsc{sub-MathVista} at the 10\% significance level.

McNemar’s test is used to test the within-question equality of proportions \cite{mcnemar}. \Cref{tab:conformist_numbers_measure} shows that, for the \textsc{sub-}MATH-V dataset, all models have p-values below the significance level. Thus, the test provides strong evidence to reject the null hypothesis that the models achieve similar results on identical questions.

For \textsc{sub-MathVista}, llava-onev-7B, internlm2d5-7B, and vl-rethink-7B fail to reject the null hypothesis because their p-values are not below the significance level. The other models -- qwen2.5-vl-7B, qwen-vl-chat, qwen3-vl-30B, qwen2.5-vl-72B, and vl-rethink-72B -- have McNemar p-values below the significance level.

For \newdataName{}, llava-onev-7B, qwen3-vl-30B, and qwen2.5-vl-72B fail to reject the null hypothesis. The remaining models -- internlm2d5-7B, qwen2.5-vl-7B, vl-rethink-7B, qwen-vl-chat, and vl-rethink-72B -- have p-values below the significance level providing strong evidence to reject null hypothesis of comparable performance of model in identical question.

\section{\qapairCrit{}}
\label{sec:coherence_section}

While the previous tasks test a model's ability to \emph{generate} correct answers, this task tests its ability to \emph{verify} them.
Given a question--answer pair, the model must judge whether the answer is correct (``yes'') or incorrect (``no''), as shown in \Cref{subfig:coherence_prompt}.
This measure evaluates the model's ability to distinguish correct answers from incorrect ones by applying mathematical knowledge and logical reasoning. If the prompt contains an incorrect answer, the model is expected to reject it.

As generative models, LLMs and MLLMs are not conventionally assessed using metrics such as precision, recall, or specificity. Since the model's output is restricted to ``yes'' or ``no'', the task is treated as binary classification, enabling the use of precision, recall, specificity, and accuracy as evaluation metrics.

Precision (P) determines how often (M)LLMs classify a question-answer pair as correct that is actually correct.
Recall (R) determines how frequently (M)LLMs recognize a correct question-answer pair in a given dataset. Precision and recall are considered together for a sound evaluation of discrimination capabilities. Specificity (S) gives models measures to be precise in identifying incorrect question-answer pair. 
With respect to the goals, the comparison of Precision, Recall and Specificity could reveal classification biases.
A model with high recall but low specificity for a balanced dataset (e.g., close to the ``Always Yes'' baseline) exhibits \emph{high bias}---it tends to accept any answer.
A truly math-attuned model should perform well on all three.

\subsection{Results}
\label{sec:results_coherence}

\begin{table}
\centering
\begin{adjustbox}{max width=\textwidth}
\begin{tabular}{lcccccccccccccccc}
    \toprule
 {MLLM Model}  &  \multicolumn{4}{c}{\textsc{sub-MathVista}} &   \multicolumn{4}{c}{\textsc{sub-}MATH-V} &   \multicolumn{4}{c}{\newdataName{}} &   \multicolumn{4}{c}{Geometry3K}
     \\ \cmidrule{2-17}
     & {P} &  {R} & {S} & {Acc} & {P} &  {R} & {S} & {Acc} & {P} &  {R} & {S} & {Acc} & {P} &  {R} & {S} & {Acc}    \\    \midrule
    llava-onev-7B & 78.2 & 95.4& 73.5 &  84.4 & \underline{55.2} & \textbf{90.2} & \underline{26.9} &58.6 & 68.5& 84.7 & 61.0 & 72.8 &  56.4 &  82.0  & 36.7 & 59.3  \\    \midrule
    internlm2d5-7B  &93.9 & 87.0 & 94.4 & \textbf{90.7} & 58.7 & 74.6 & 47.6 & 61.1  & 62.5 & 78.0 & 53.2 &65.6 &  53.6 & 80.5  & \underline{30.3} &  \underline{55.3}\\    \midrule
    qwen2.5-vl-7B  & 87.0 & 70.0  & 89.5 & 79.7 & 62.8 & \underline{41.7} & \textbf{75.3} & 58.5 & 81.6 &\underline{37.0} & 91.7 &64.3  &  63.9 &  \underline{39.2} & \textbf{77.9} &  58.5 \\   \midrule
    qwen-vl-chat & \underline{57.5} & \textbf{98.5}  & \underline{27.2} & \underline{62.8} &  61.8 & \underline{41.7}  & 74.2 & \underline{58.0} &  \underline{56.9}&\textbf{95.4}& \underline{27.7} & \underline{61.6} & \underline{49.9}  &  \textbf{92.9}  & 65.0 & 64.9     \\    \midrule
    vl-rethink-7B  & 90.6 & 71.4 & 92.6 & 82.0  & 62.0 & 61.2  & 62.5 & 61.8& 79.6&52.3 & 86.6 & 69.4 & 60.3  & 61.4  & 59.6 &  60.5     \\    \midrule
    qwen3-vl-30B & 93.6 & 67.1  & 95.4 & 81.3 & 65.8 & 72.7 & 62.2 &  \textbf{67.5}& \textbf{92.4}&79.2& 93.5 &  \textbf{86.3}&68.4 &70.1 & 67.7 &  \textbf{68.9}    \\    \midrule
     vl-rethink-72B & \textbf{96.8} & \underline{62.0}  & \textbf{98.0} &  80.0&\textbf{68.3} & 53.6 & 75.1 &   64.3& 87.7 &37.5 & \textbf{94.8} & 66.1&  \textbf{68.5}&60.2  & 72.3 & 66.3 \\ \midrule
     qwen2.5-vl-72B & 92.7 & 77.3  & 93.9 &  85.6& 66.5 &58.1  & 70.7 & 64.4& 85.7&46.7 & 92.2 & 69.4& 66.3  &  62.0  & 68.4 &  65.2      \\    \midrule
    Always ``Yes'' &   50. &  100. & 0.0 &  50. & 50. &  100.  & 0.0 &  50.  &   50. &  100.  & 0.0 &  50. &   50. &  100.  & 0.0 &  50.    \\    \midrule
    Always ``No''  &  \textemdash  & 0.0   & 100.  &  50.  &  \textemdash  & 0.0   & 100. &  50.  &  \textemdash  & 0.0   & 100. &  50.  &  \textemdash  & 0.0   & 100. &  50.     \\
    \bottomrule
  \end{tabular}
 \end{adjustbox}
    \caption{\qapairCrit{} performance for MLLMs, which take both image and text inputs. Each dataset uses a balanced ratio of correct and incorrect question--answer pairs. \underline{Underlining} indicates the lowest score and \textbf{boldface} indicates the highest score across models.}
    \label{tab:qa_all_four}
\end{table}

\Cref{tab:qa_all_four} gives precision, recall, specificity and accuracy of evaluated MLLM models.
\textsc{sub-MathVista} contains many simple arithmetic calculations derived from identifying objects and their attributes within images. All evaluated models achieve an accuracy above 62\%. Among them, qwen-vl-chat performs close to the ``Always Yes'' baseline, exhibiting the highest recall but the lowest precision, accuracy, as shown in \Cref{tab:qa_all_four}. This indicates that qwen-vl-chat is the weakest discriminator between correct and incorrect question–answer pairs. qwen2.5-vl-72B  and llava-onev-7B demonstrate comparable accuracy on the \qapairCrit{} task for \textsc{sub-MathVista}. However, llava-onev-7B achieves higher recall, whereas qwen2.5-vl-72B attains higher precision. Consequently, llava-onev-7B is more sensitive to correctly identifying valid question–answer pairs, while qwen2.5-vl-72B is more precision-oriented. vl-rethink-7B, qwen2.5-vl-7B, vl-rethink-72B  and qwen3-vl-30B obtain  accuracy ranging from 79\% to 82\%. Among these models, vl-rethink-7B, vl-rethink-72B and qwen3-vl-30B achieve precision higher than 90\%. In contrast, vl-rethink-72B exhibits the lowest recall across all models, indicating a significant failure to identify correct question–answer pairs. internlm2d5-7B achieves the highest accuracy on \textsc{sub-MathVista}. With precision exceeding 90\% for identifying correct question–answer pairs and specificity above 90\% for rejecting incorrect ones, this model emerges as a strong discriminator on \textsc{sub-MathVista}, while maintaining a recall of 87.0\%.

From the results presented in \Cref{tab:qa_all_four} for \textsc{sub-}MATH-V, it is evident that the most models
struggle to distinguish between correct and incorrect answers, the highest accuracy being 67.5\%
achieved by qwen3-vl-30B. qwen-vl-chat, llava-onev-7B and qwen2.5-vl-7B perform poorly in discriminating question–answer pairs, as indicated by their accuracy scores falling
below 60\%, even though llava-onev-7B has the highest recall among all evaluated models.
qwen2.5-vl-7B and qwen-vl-chat exhibit the lowest recall for \textsc{sub-}MATH-V, suggesting reduced sensitivity in detecting true
question–answer pairs. In particular, llava-onev-7B behaves like an “Always yes” system, showing
extremely poor precision. All evaluated metrics for internlm2d5-7B, vl-rethink-7B, vl-rethink-72B, qwen3-vl-30b, and qwen2.5-vl-72b  exceed random-chance performance, although accuracy remains below 70\%.


For \newdataName{}, qwen-vl-chat performs the worst and is not far from behaving like an ``Always yes'' model, exhibiting the highest recall. qwen2.5-vl-7B shows the lowest recall in identifying true question–answer pairs from the balanced dataset. vl-rethink-72B and qwen2.5-vl-72B also achieve recall below 50\%. qwen3-vl-30B attains the best performance, with the highest precision and an accuracy of 86.3\% on \newdataName{}. llava-onev-7B, vl-rethink-7B, and internlm2d5-7B achieve precision and recall above 50\%, with accuracy exceeding 65\%. Although vl-rethink-72B  and qwen2.5-vl-72B obtain precision above 85\%, they suffer from very low recall and only moderate accuracy. Overall, all evaluated models achieve accuracy above 60\% on \newdataName{}.

For Geometry3K, qwen-vl-chat again behaves similarly to an ``Always yes'', achieving the highest recall (92.9\%) but only random-chance precision. qwen2.5-vl-7B is the only model with recall below 50\%, at 39.2\%. All evaluated models obtain accuracy ranging from 55 to 69\%. llava-onev-7B and internlm2d5-7Bexhibit high recall, although their precision and accuracy remain in the 53-59\% range. vl-rethink-72B and qwen2.5-vl-72B demonstrate comparable performance across all evaluated metrics on the Geometry3K dataset. qwen2.5-vl-7B and vl-rethink-7B show similar precision and accuracy, but vl-rethink-7B demonstrates significantly higher sensitivity (61.4\%) in detecting true question–answer pairs.
qwen3-vl-30B achieves the best overall accuracy, with 68.4\% precision and 70.1\% recall.
Results on LLMs for \qapairCrit{} are discussed in \Cref{sec:llms_eval}.
\section{\existSolution{}}
\label{sec:exist_solution}

\begin{figure}
    \centering
    \small
    \begin{subfigure}{0.45\textwidth}
    \centering
        \includegraphics[width=0.5\linewidth]{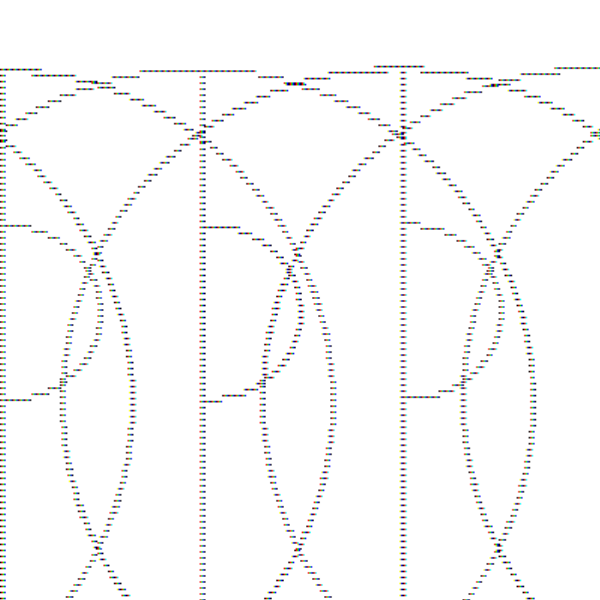}\\
        {In the diagram, a semicircle is drawn passing through the center of bigger circle. If the radii of semicircle is 10, what is the perimeter of the circle?}
        \caption{Infinite solution: \{$2\pi R: R>10$\}}
        \label{subfig:geo_infinite}
    \end{subfigure} 
    \hspace{0.3em}
\begin{subfigure}{0.48\textwidth}
\centering
\includegraphics[width=0.7\linewidth]{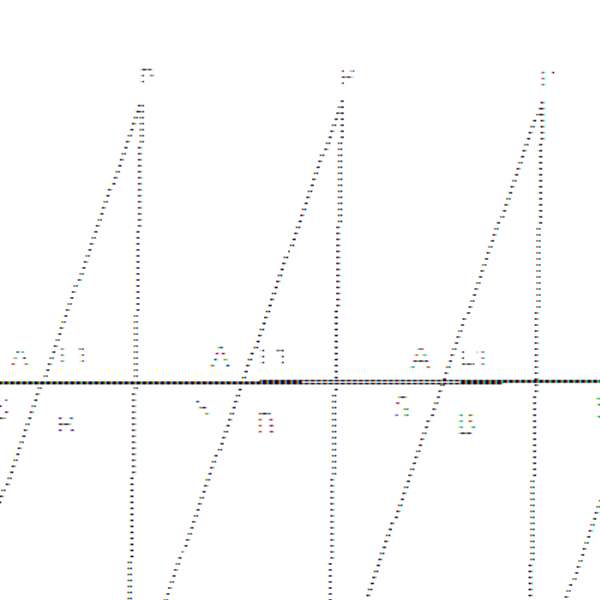}\\
   {In the figure, PQR is a triangle, and a line L1, parallel to side QR, cuts the other two sides, forming a 125-degree angle labeled A. If angle S measures 59 degrees, what is the measure of angle B?}
    \caption{No solution}
    \label{subfig:geo_nosol1}
    \end{subfigure} 
    \vspace{0.5em}   
    \begin{subfigure}{0.45\textwidth}
    \centering
    {If 2w + 4x + 6y = 7, w + 2x + 3y = 14 and 3w + 6x + 9y = 21. Find x.}
    
    \caption{No solution}
    \label{subfig:eq_nosol2}
    \end{subfigure}
    \hspace{0.3em}
    \begin{subfigure}{0.45\textwidth}
    \centering
    {$x^2 = 1$. Solve for x in $\mathbb{R}$.}
    
    \caption{Two solutions: \{1, -1\}}
    \label{subfig:eq_twosol}
    \end{subfigure}
    \caption{\subref{subfig:geo_infinite} is an example of a mathematical problem with infinitely many solutions. \subref{subfig:geo_nosol1} and 
    \subref{subfig:eq_nosol2} are mathematical problems with no valid solution. \subref{subfig:eq_twosol} is an example of a mathematical problem with two solutions.}
    \label{fig:exist_sol_exam}
\end{figure}

This section presents the third facet: reasoning about the existence and uniqueness of solutions. Mathematical problems may have no solution, a unique solution, or multiple solutions. When multiple solutions exist, their number may be finite, countably infinite, or uncountably infinite. Distinguishing among these cases is a fundamental aspect of mathematical reasoning.

Since verifying the existence of a solution is fundamental in mathematics, it should be a mandatory check for any mathematical system or model before attempting to solve a problem. 
From this perspective, the importance of identifying cases in which a solution cannot be determined is emphasized.
Such situations may arise due to false premises, inconsistent premises, the absence of a valid solution, or the presence of infinitely many solutions. 

Mathematical problem solving does not inherently assume the existence of a unique solution. 
Hence, it is crucial for a mathematically capable system to recognize and handle such solution scenarios.
In \Cref{fig:exist_sol_exam}\subref{subfig:geo_infinite}, if $R$ denotes the radius of the circle, the perimeter is given by $2\pi R$. Since $R>10$ (the diameter of the semicircle), there exist infinitely many valid values of $R$, and therefore infinitely many solutions.\footnote{Here, infinite refers to having the cardinality of $\mathbb{R}$.}

In \Cref{fig:exist_sol_exam}\subref{subfig:geo_nosol1}, when solving for angle $B$, it follows that $B = 125^\circ$ because it is vertically opposite to angle $A$. 
However, since angle $S$ and angle $B$ form a linear pair, their sum must be 180$^\circ$. 
This leads to a contradiction; therefore, no valid solution exists for the angle $B$. Likewise, in \Cref{fig:exist_sol_exam}\subref{subfig:eq_nosol2}, first equation’s left-hand side is twice the second equation’s, but their right-hand sides do not have the same proportion, hence it has no solution.

When solving for $x$ in \Cref{fig:exist_sol_exam}\subref{subfig:eq_twosol}, the nonempty, non-unique solution set \{1, -1\} is obtained.


\subsection{Dataset}
\label{sec:exist_sol_dataset}

The curated \secondNewData{} dataset for evaluating \existSolution{} consists of 600 samples.
It contains 286 questions that have no solution due to false premises and 314 questions that have infinitely many solutions due to variable dependency. 
The dataset, its generation code, and experimental data are publicly available.\footnote{\url{https://github.com/kajalnegi/ParallelMath/blob/main/data/NoUni.zip}} This dataset is generated using code.\footnote{\url{https://github.com/kajalnegi/ParallelMath/tree/main/src}} A new dataset can be regenerated with different settings to produce samples of math problems. \Cref{tab:exist_sol_exam} (see \Cref{sec:second_new_data}) presents examples from \secondNewData{}.


\subsection{Results}

\begin{table}[htp]
\small
    \centering
    \begin{tabular}{c|cc}
    \toprule
        Model & No solution & Accuracy
        \\ \midrule
        llava-onev-7B &  24 & 0.084  \\ \midrule
    internlm2d5-7B  &  12& 0.042\\ \midrule
    qwen2.5-vl-7B   & 30 & 0.105 \\
   \midrule
    qwen-vl-chat  &3 & 0.010
    \\
    \midrule
    vl-rethink-7B  & 20 & 0.070\\
    \midrule
    qwen3-vl-30B  & 59 & 0.206
    
    \\ \midrule
     vl-rethink-72B  & 32 & 0.112\\ \midrule
     qwen2.5-vl-72B  & 28 &  0.098
     \\ \bottomrule
    \end{tabular}
    \caption{Performance on the ``no solution'' subset of \secondNewData{} using the Math Prompt. The ``No solution'' column gives the \emph{count} of samples correctly identified by each model out of 286 total samples.}
    \label{tab:no_solution_score}
\end{table}

\begin{table}[ht]
\small
    \centering
    \begin{tabular}{c|ccc}
    \toprule
        Model & Correct equation & Accuracy & Cardinality detection
        \\ \midrule
        llava-onev-7B &  29&  0.092&0.296\\ \midrule
    internlm2d5-7B & 15 &0.048 & 0.045\\ \midrule
    qwen2.5-vl-7B   & 24 &0.076& 0.436 \\
   \midrule
    qwen-vl-chat  &13 &0.041 &0.0
    \\
    \midrule
    vl-rethink-7B  & 13& 0.041&0.261 \\
    \midrule
    qwen3-vl-30B  & 14 & 0.045&0.828
    
    \\ \midrule
     vl-rethink-72B  & 15 & 0.048&0.462\\ \midrule
     qwen2.5-vl-72B  &16& 0.051&0.548
     \\ \bottomrule
    \end{tabular}
    \caption{Performance on the ``infinitely many solutions'' subset of \secondNewData{} using the Math Prompt. ``Correct equation'' gives the \emph{count} of samples for which the generated equation is correct, and ``Cardinality detection'' gives the proportion of samples for which the model explicitly identifies the solution set as infinite, out of 314 total samples.}
    \label{tab:infinite_many_score}
\end{table}

All models perform poorly on mathematical problems with ``no solution'' and ``infinitely many solutions''. 
Performance drops sharply relative to the answer accuracy observed in \Cref{sec:correctness_accuracy}: accuracy does not exceed 20.6\% on the ``no solution'' subset (\Cref{tab:no_solution_score}) or 9.2\% for correct-equation generation on the ``infinitely many solutions'' subset (\Cref{tab:infinite_many_score}).

qwen3-vl-30B achieves the best accuracy (20.6\%), correctly identifying 59 of 286 ``no solution'' problems.
Among the 7B models, qwen2.5-vl-7B leads at 10.5\%, while qwen-vl-chat achieves a mere 1.0\% (3 correct out of 286).
The two 72B models perform modestly better (9.8\% and 11.2\%), but remain far below the levels they achieve on standard accuracy tasks (\Cref{tab:answer_accuracy_all}).

qwen3-vl-30B correctly identifies the equations in only 14 out of 314 problems. For mathematical problems with infinitely many solutions, many models tend to derive a single answer by assuming values for variables. 
llava-onev-7B identifies the highest number of correct equations for systems of equations with infinitely many solutions. 
qwen2.5-vl-7B achieves the second-highest accuracy in generating the correct final equation. 
All other models perform worse than qwen2.5-vl-7B on correct-equation generation, with accuracies around 4--5\%.

At the same time, qwen3-vl-30B identifies that the system of equations has infinitely many solutions in 82.8\% of cases. 
qwen-vl-chat does not mention solution cardinality for any question. 
llava-onev-7B and vl-rethink-7B correctly mention cardinality in 26--30\% of cases. 
This suggests a strong bias toward producing a single answer: when a problem admits a continuum of solutions, models often select one specific value and present it as the answer, disregarding the multiplicity. The ``Cardinality detection'' results reported in \Cref{tab:infinite_many_score} are obtained using the code snippet described in \Cref{code2}.

\section{Conclusions}
\label{sec:conclusions}

In this work, mathematical reasoning in (M)LLMs was evaluated using a framework of four complementary tasks: Answer Accuracy, \identQConsistent{}, \qapairCrit{}, and \existSolution{}. Together, these tasks provide a more comprehensive picture of model capabilities. 
Two novel datasets, \newdataName{} and \secondNewData{}, were introduced to target specific reasoning challenges: consistency under transformation and recognizing solution existence, respectively. A range of existing datasets (\textsc{sub-MathVista}, \textsc{sub-}MATH-V, and Geometry3K) were also evaluated under the framework.

With respect to \textbf{Answer Accuracy} (\Cref{sec:correctness_accuracy}),
all models perform poorly on challenging datasets: no multimodal model exceeds 25\% on \textsc{sub-}MATH-V, and even the best 72B models remain below 50\% on Geometry3K.
Performance varies dramatically across datasets, with the gap between \textsc{sub-}MATH-V and \textsc{sub-MathVista} exceeding 50 percentage points for some models.
Larger models generally outperform smaller ones, but not consistently: qwen2.5-vl-7B achieves the highest accuracy on \newdataName{} despite being outperformed elsewhere. 

In the context of \textbf{\identQConsistent{}} (\Cref{sec:measure_conformism}), all models exhibit non-zero correctness inconsistencies ($C > 0$) when presented with geometrically transformed but mathematically identical problems.
The adjusted metric $C_{adj}$ reveals that for some models (qwen-vl-chat: $C_{adj}$ up to 0.86), nearly all cases where the model answers at least one variant correctly are inconsistent.

The verification task \textbf{\qapairCrit{}} (\Cref{sec:coherence_section}) shows that while some models achieve moderate accuracy on \textsc{sub-MathVista} (up to 85.6\%), performance drops significantly on more challenging datasets, with accuracy below 70\% on \textsc{sub-}MATH-V and Geometry3K.
Several models exhibit strong biases: qwen-vl-chat behaves like an ``Always Yes'' baseline across all datasets, while vl-rethink-72B tends toward excessive conservatism.

The \textbf{\existSolution{}} task (\Cref{sec:exist_solution}) is the weakest area for all evaluated models: no model exceeds 20.7\% accuracy on the ``No solution'' split of the \secondNewData{} dataset.
Models consistently fail to recognize problems with no solution or infinitely many solutions, instead ``forcing'' a plausible-looking answer.

Considering the outcomes across all tasks, several key patterns are observed.
First, \emph{no model dominates across all tasks}: models that lead on accuracy often show poor consistency in identical query or response verification, and vice versa.
Second, \emph{model size does not uniformly improve reasoning quality}. Larger models are generally more accurate but not necessarily more consistent or better at answer verification.
Third, \emph{discriminatory capacities are model-specific and dataset-independent}: the ``Always Yes'' tendency of qwen-vl-chat and the poor sensitivity of vl-rethink-72B persist across datasets and tasks.

These findings point to several directions for future work.
The near-total failure on \secondNewData{} highlights a critical blind spot on handling ill-posed problems. 
Training data should include problems with no solution, multiple solutions, and insufficient information, to account for the existence of a solution and completeness of the solution set. 
Another weakness that emerged is the limited consistency of models when presented with equivalent questions. Current training procedures do not explicitly encourage consistency under equivalent formulations. Augmenting training data with transformed variants, or adding consistency-aware objectives, may improve $C$ and $C_{adj}$. 
The gap between problem-solving and answer-verification suggests that verification-aware training (e.g., self-verification loops) may improve both skills of consistency and answer verification.
We tested the framework on multi-modal models with a focus on geometry, yet it is applicable to any mathematical domain with a well-defined notion of equivalence. Extending it to algebra, calculus, probability, and other mathematical domains is a natural next step.

\section{Limitations}
\label{sec:more_complexity}

\paragraph{Mathematical scope.}
The evaluation is restricted to limited topics including high-school-level geometry, arithmetic, and topics like mathematical proof are not covered.

\paragraph{Language.}
All datasets, prompts, and evaluations are in English only. The findings may not generalize to other languages, yet the current research on (M)LLM is dominantly focused on English, so it is expected that at the current time the observed results represent the state of the art in mathematical reasoning for (M)LLMs.

\paragraph{Model selection.}
We evaluate 8 open-weight models from four families. Closed-source models (e.g., GPT-4o, Gemini) and recently released reasoning-specialized models are not included. Performance patterns may differ for these architectures.

\section{Acknowledgment}
Kajal Negi's work was supported by project ``Italian Strengthening of ESFRI RI RESILIENCE'' (ITSERR), funded by the European Union under the NextGenerationEU funding scheme (CUP B53C22001770006). 

\bibliography{custom.bib}

\clearpage

\appendix

\section{Qualitative Error Analysis}
\label{sec:type_error}
\begin{figure}[ht]
\centering
\begin{subfigure}{0.8\textwidth}
\includegraphics[width=\linewidth]{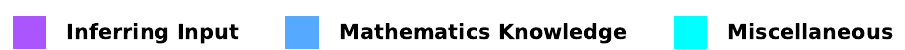}
\end{subfigure} \\
\begin{subfigure}{0.40\textwidth}
\includegraphics[width=\linewidth]{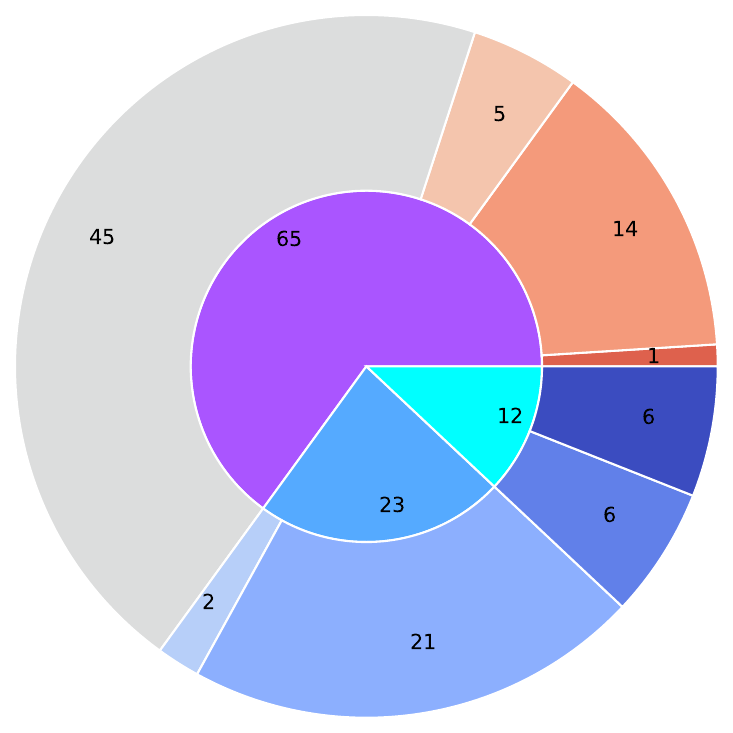}
\end{subfigure}
    \begin{subfigure}{0.4\textwidth}
\includegraphics[width=\linewidth]{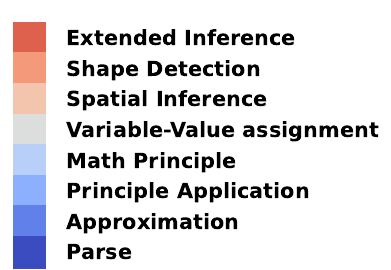}
\end{subfigure}
\caption{Error analysis of 100 qwen2.5-vl-72B answers to Geometry3K questions with the Math Prompt.} \label{fig:error_types}
\end{figure}

Understanding model performance requires examining not only whether errors occur, but also the nature of those errors. Error analysis helps distinguish mathematical errors from other types of failures and further classifies them according to the underlying mathematical logic or concepts involved \cite{zhang2025mathematicalcomputationreasoningerrors,shrestha2025mathematicalreasoninglargelanguage}.
To gain insight into model errors, a targeted manual evaluation was conducted on 100 incorrect qwen2.5-vl-72B responses generated using the Math Prompt.\footnote{The annotation process was carried out by a single annotator with an M.Sc. in mathematics.}
This analysis is intended to illustrate error patterns rather than to provide a definitive taxonomy of all multimodal LLM mathematical errors.
 Geometry3K is an image-intensive dataset and is therefore useful for analyzing multimodal LLM error patterns while keeping annotation costs manageable. qwen2.5-vl-72B is a 72B-parameter model and is among the best-performing models on highly descriptive datasets such as Geometry3K and \textsc{sub-}MATH-V. 

This analysis provides qualitative and quantitative insight into the model's erroneous responses. The classification was based on error types identified during manual inspection. Each error was recorded at the point where the first instance of that error appeared in the model's response, based on the assumption that a fundamental mistake leads to the final incorrect answer; this produces a multi-class annotation scheme. 

\begin{figure}[!htp]
\centering
\footnotesize
  \begin{errorexample}[frametitle=Inferring Input - Spatial inference - Model: qwen2.5-vl-72B]
    \hlqa{Question}:{Find x in the figure.}
    \hlqa{Correct Answer}: {14}\\
\includegraphics[width=0.2\textwidth]{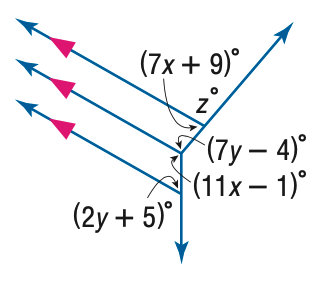}
To solve for \( x \) in the given figure, we need to use the properties of angles formed by intersecting lines and parallel lines cut by a transversal. Here's the step-by-step process:
1. **Identify the relationship between the angles:**
   - \hlmath{The angles $ (7x + 9)^\circ$ and $ (11x - 1)^\circ $ are supplementary} because they form a linear pair (they add up to $ 180^\circ $).
2. **Set up the equation based on the supplementary angle property:**
   (7x + 9) + (11x - 1) = 180
3. **Combine like terms:**
\begin{align*}
   7x + 11x + 9 - 1 &= 180\\
   18x + 8 &= 180
\end{align*}
4. **Isolate the variable \( x \):**
\begin{align*}
   18x &= 180 - 8\\ 
   18x &= 172 
\end{align*}
5. **Solve for \( x \):**
\begin{align*}
   x &= \frac{172}{18}\\
   x &= \frac{86}{9}
\end{align*}
\#\#\#\#86/9
  \end{errorexample}
\caption{Model answer by qwen2.5-vl-72B with error type \hlmath{Inferring Input - Spatial inference}.}
  \label{subfig:wrong_align}
\end{figure}

\begin{figure}[ht]
    \centering
\footnotesize 
\begin{errorexample}[frametitle=Inferring Input - Variable-value assignment - Model: qwen2.5-vl-72B]
    \hlqa{Question}:{Find the measure of the altitude drawn to the hypotenuse.
} \hlqa{Correct Answer}: {$\sqrt { 336 }$}
    \includegraphics[width=0.2\textwidth]{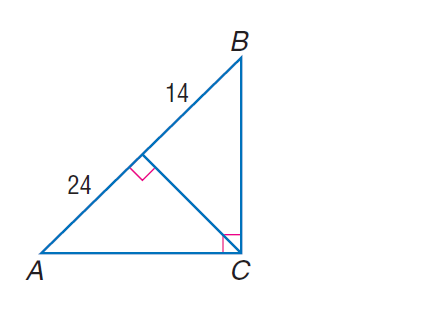}
To solve for the measure of the altitude drawn to the hypotenuse in the given right triangle \( \triangle ABC \), we can use the geometric mean theorem (also known as the altitude-on-hypotenuse theorem). This theorem states that the altitude to the hypotenuse of a right triangle is the geometric mean of the two segments it divides the hypotenuse into.
Here's the step-by-step calculation:
1. Identify the lengths of the legs and the hypotenuse:
   - \hlmath{Leg \( AC = 24 \)}
   - Hypotenuse \( AB = 14 \)

2. Let the altitude from \( C \) to \( AB \) be \( h \).

3. According to the geometric mean theorem:
   \[
   h^2 = AC \times BC
   \]

4. We need to find \( BC \). Using the Pythagorean theorem in \( \triangle ABC \):
   \[
   AB^2 = AC^2 + BC^2
   \]
   \[
   14^2 = 24^2 + BC^2
   \]
   \[
   196 = 576 + BC^2
   \]
   \[
   BC^2 = 196 - 576
   \]
   \[
   BC^2 = -380 \quad 
   \]
 (\text{This indicates an error in the problem setup})
Since the problem setup seems incorrect with the given values, let's assume the correct values and recheck:
If we assume the correct values, then:
\[
h = \sqrt{AC \times BC}
\]
Given the correct values, the final numeric answer would be calculated accordingly.
\#\#\#\# 12
\end{errorexample}
 \caption{Model Answer by qwen2.5-vl-72b with error type \hlmath{Inferring Input - Variable-value assignment}.}
\label{subfig:wrong_assoc}
\end{figure}

\begin{figure}[!htp]
\centering
\footnotesize
\begin{errorexample}[frametitle=Inferring Input - Extended Inference - Model: qwen2.5-vl-72B]
\includegraphics[width=0.16\textwidth]{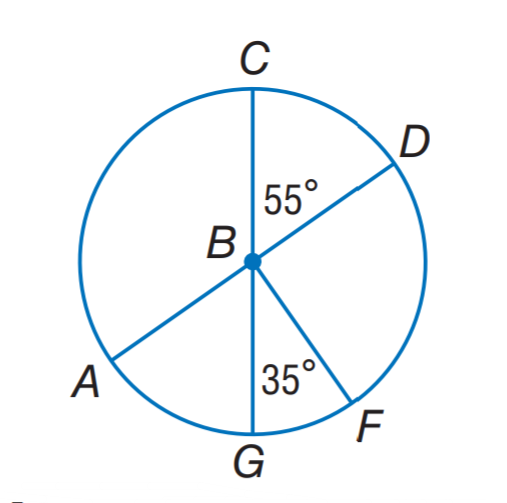}
    \hlqa{Question}: {A D and C G are diameters of $\odot$ B. Find $m \widehat{}$ A G.} \hlqa{Correct Answer}: {55}\\

 1. To find  $m \widehat{AG}$, we need to understand the relationship between the given angles and the circle's properties.
2. Since  AD  and  CG  are diameters of the circle, \hlmath{they divide the circle into four equal parts, each part being  $90^\circ$ }.
3. The angle  $\angle CBD = 55^\circ$  and $\angle GBF = 35^\circ$. These angles are central angles subtended by arcs CD  and GF respectively.
4. The total angle around point B is $360^\circ$. Therefore, the remaining angle $\angle ABG$ can be calculated as follows:
\begin{align*}
    \angle ABG &= 360^\circ - (\angle CBD + \angle GBF + 90^\circ + 90^\circ) = 360^\circ - \\&(55^\circ + 35^\circ + 90^\circ + 90^\circ) \\
    &= 360^\circ - 270^\circ = 90^\circ
\end{align*}
5. Since $\angle ABG$  is a central angle, it subtends arc  AG. Therefore,  m $\widehat{AG} = 90^\circ$.
\#\#\#\#90
\end{errorexample}
\caption{Model answer by qwen2.5-vl-72B with error type, \hlmath{Inferring Input - Extended Inference}.}
\label{subfig:assume_info}

\end{figure}

\begin{figure}[ht]
\footnotesize
\begin{errorexample}[frametitle=Inferring Input - Shape detection - Model: qwen2.5-vl-72B]
    \hlqa{Question}:{ Find the value of x.}
    \hlqa{Correct Answer}: {58}\\
    \includegraphics[width=0.2\textwidth]{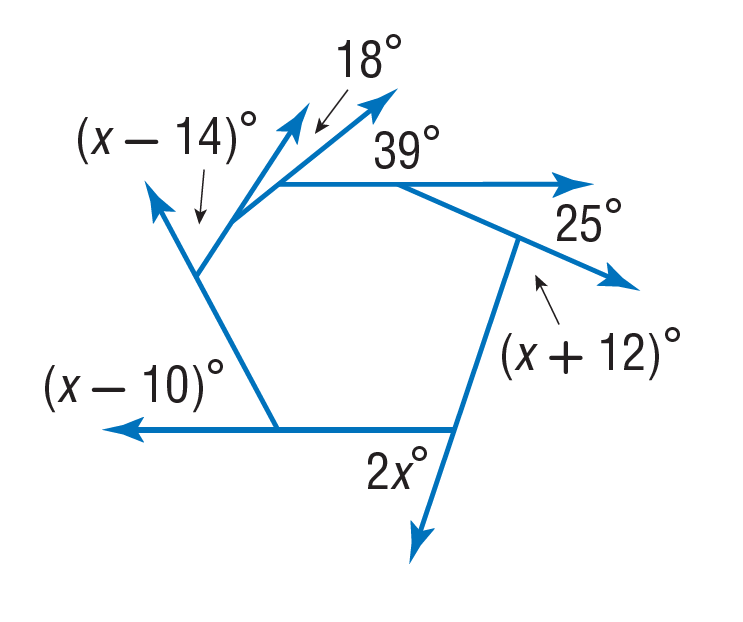}
 To solve for ( x ) in the given figure, we need to use the fact that the sum of the interior angles of a \hlmath{pentagon} is ( $540^{\circ}$  ). The formula for the sum of the interior angles of an ( n )-sided polygon is $( (n-2) \times 180^\circ )$, and for a pentagon ( n = 5 ), it is  $(5-2) \times 180^\circ = 3 \times 180^\circ = 540^\circ )$.

The given angles are:- $( (x - 14)^\circ )$ \\
$( 18^\circ )- ( 39^\circ ) 25^\circ-  (x + 12)^\circ ) - ( (x - 10)^\circ )-  2x^\circ $
We can set up the equation for the sum of these angles:
\begin{align*}
 (x - 14) + 18 + 39 + 25 +\\
 (x + 12) + (x - 10) + 2x &= 540
 \end{align*}
 Combine like terms:
 \begin{align*}
 (x - 14) + 18 + 39 + 25 + \\
 (x + 12) + (x - 10) + 2x &= 540\\
 x - 14 + 18 + 39 + 25 \\
 + x + 12 + x - 10 + 2x &= 540\\
 x + x + x + 2x - 14 + 18 \\
 + 39 + 25 + 12 - 10 &= 540\\
 5x + 60 = 540
 \end{align*}
 Subtract 60 from both sides: \begin{align*}
 5x &= 480
\end{align*} 
Divide by 5: 
x = 96   \#\#\#\#96
\end{errorexample}
 \caption{Model Answer by qwen2.5-vl-72b \hlmath{Inferring Input - Shape detection}.}
  \label{subfig:wrong_2d} 
\end{figure}

\begin{figure}[ht]

\footnotesize 
\begin{errorexample}[frametitle=Miscellaneous - Parse - Model: qwen2.5-vl-72B]
    \includegraphics[width=0.16\textwidth]{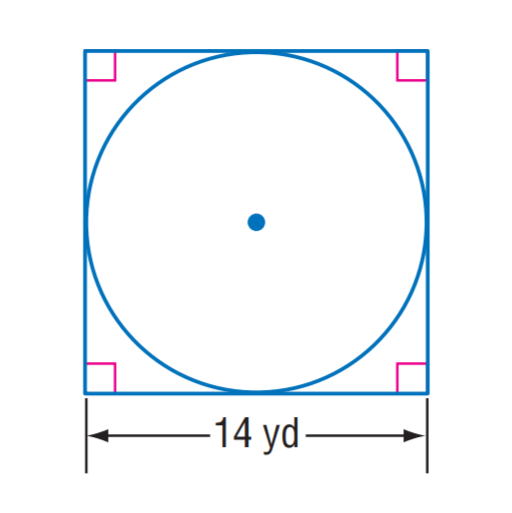}

    \hlqa{Question}:{The square is circumscribed to the circle. Find the exact circumference of the circle.
}
    \hlqa{Correct Answer}: {14 $\pi$
}\\

1. **Identify the relationship between the square and the circle**: Since the square is circumscribed around the circle, the diameter of the circle is equal to the side length of the square.
2. **Determine the side length of the square**: The side length of the square is given as 14 yd.
3. **Calculate the diameter of the circle**: The diameter of the circle is also 14 yd because it is equal to the side length of the square.
4. **Find the radius of the circle**: The radius \( r \) is half of the diameter. Therefore, \( r = \frac{14}{2} = 7 \) yd.
5. **Use the formula for the circumference of a circle**: The circumference \( C \) of a circle is given by \( C = 2\pi r \).
6. **Substitute the value of the radius into the formula**: \( C = 2\pi \times 7 = 14\pi \).
\end{errorexample}

  \caption{Model Answer by qwen2.5-vl-72b, for error type \hlmath{Miscellaneous, Parse}.}
  \label{fig:parse_error}
\end{figure}

\begin{figure}[ht]
\centering
\footnotesize 

\begin{errorexample}[frametitle=Mathematics Knowledge - Math principle - Model: qwen2.5-vl-72B]
    \includegraphics[width=0.16\textwidth]{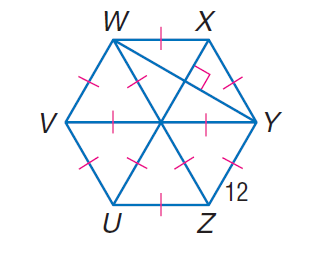}
    \hlqa{Question}:{In regular hexagon U V W X Y Z, the side is 12 centimeters long. Find W Y.
}
    \hlqa{Correct Answer}: {$12\sqrt {3}$
}\\
 
1. **Identify the properties of the regular hexagon**: In a regular hexagon, all sides are equal and all internal angles are 120 degrees. \hlmath{The diagonals that connect every other vertex} \hlmath{ (like WY) are twice the length of the side of} \hlmath{ the hexagon.}
2. **Determine the length of diagonal WY**: Since WY is a diagonal connecting every other vertex in the hexagon, its length is twice the length of one side of the hexagon. Given that each side of the hexagon is 12 cm, the length of WY is \(2 \times 12 = 24\).
3. **Final Calculation**: The length of WY is 24.
\#\#\#\#24
\end{errorexample}
 \caption{Model Answer by qwen2.5-vl-72b for error type \hlmath{Mathematics Knowledge, Math principle}.}
\label{fig:incorrect_principle}
\end{figure}

\begin{figure}
\centering
\footnotesize
    \begin{errorexample}[frametitle=Miscellaneous - Approximation - Model: qwen2.5-vl-72B]
        \hlqa{Question}:{Find x. Round to the nearest tenth.}
    \hlqa{Correct Answer}: {30.2}\\
   \includegraphics[width=0.2\textwidth]{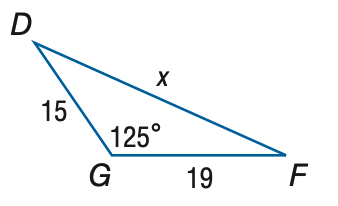}
To solve for \( x \) in the given triangle \( DGF \), we can use the Law of Cosines. The Law of Cosines states:
\[ c^2 = a^2 + b^2 - 2ab \cos(C) \]
Here, \( c = x \), \( a = 15 \), \( b = 19 \), and \( C = 125^\circ \).
\#\#\# Step-by-Step Calculation:
1. **Substitute the known values into the Law of Cosines formula:**
\[
   x^2 = 15^2 + 19^2 - 2 \cdot 15 \cdot 19 \cdot \cos(125^\circ)
   \]
2. **Calculate the squares of the sides:**
\[
   15^2 = 225
   \]
   \[
   19^2 = 361
   \]
3. **Calculate the product of the sides and the cosine of the angle:**
First, find \( \cos(125^\circ) \). Using a calculator, \( \cos(125^\circ) \approx -0.5736 \).
\[
   2 \cdot 15 \cdot 19 \cdot (-0.5736) = 2 \cdot 15 \cdot 19 \cdot -0.5736 = -334.824
   \]
4. **Substitute these values back into the equation:**
\[
   x^2 = 225 + 361 - (-334.824)
   \]
   \[
   x^2 = 225 + 361 + 334.824
   \]
   \[
   x^2 = 920.824
   \]
5. **Take the square root of both sides to solve for \( x \):**
\[
   x = \sqrt{920.824} \approx 30.3
   \]
\#\#\#\# \hlmath{30.3}
    \end{errorexample}

\caption{Model answer by qwen2.5-vl-72B, for error type \hlmath{Miscellaneous - Approximation}.}
\label{subfig:approx_error}

\end{figure}

\begin{figure}
\footnotesize
    \begin{errorexample}[frametitle=Mathematics Knowledge - Principle application - Model: qwen2.5-vl-72B]
\hlqa{Question}:{ Find the variable of a to the nearest tenth. Assume that segments that appear to be tangent are tangent.}
    \hlqa{Correct Answer}: { 15.0}\\
\includegraphics[width=0.2\textwidth]{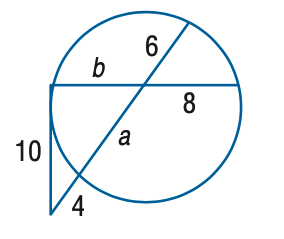}
To solve for ( a ) in the given diagram, we can use the Power of a Point theorem. The theorem states that for a point outside a circle, the product of the lengths of the segments of one secant line is equal to the product of the lengths of the segments of another secant line. 
Here's the step-by-step calculation:\\1. Identify the segments involved:  - The secant from the external point intersects the circle at two points with lengths 4 and ( a ).\\  - Another secant from the same external point intersects the circle at two points with lengths 6 and 8.\\2. Apply the Power of a Point theorem:  
\begin{align*}
      \hlmath{  4 \cdot a = 6 \cdot 8 }
\end{align*}
3. Calculate the right-hand side of the equation:
\begin{align*}
       6 \cdot 8 &= 48
\end{align*}
4. Set up the equation:   
\begin{align*}
  4a &= 48   
\end{align*}
5. Solve for ( a )
\begin{align*}
   a &= \frac{48}{4}\\
   a&= 12
\end{align*}
The value of ( a ) is already an integer, so no rounding is necessary.\#\#\#\#12
\end{errorexample}
\caption{Model Answer by qwen2.5-vl-72b with error type  \hlmath{Mathematics Knowledge,} \hlmath{Principle application}.}
  \label{subfig:incorrect_app} 
\end{figure}

The identified errors were broadly grouped into three primary categories: Inferring Input, Mathematics Knowledge, and Miscellaneous. Each of these categories was further subdivided into specific subtypes, which are described in detail below.
\begin{itemize}
    \item \textbf{Inferring Input:} This category represents instances in which the model misreads or misinterprets information from the image or text. These visual misinterpretations carry over into the model's responses.
    \begin{itemize}
        \item \textbf{Extended Inference:} This category applies when the model presents information unsupported by the provided text or image as fact. This may include treating new variables as given or replacing a supplied value with a fabricated one. 
        An example of this type of error is provided in \Cref{subfig:assume_info}. 
        
        \item \textbf{Variable-value assignment:} This error occurs when the model correctly identifies variables and values from the input but assigns values to the wrong variables. During image interpretation, the model frequently assigns numerical values to incorrect variables or entities within the diagram. Such entities include geometric components such as angles, sides, or the hypotenuse. \Cref{subfig:wrong_assoc} presents an example of this error type.
        \item \textbf{Shape detection:} The model's response explicitly mentions a line or polygon that does not exist in the image, or identifies a different shape with the same name, indicating incorrect visual recognition. \Cref{subfig:wrong_2d} gives an example in which the model detects the wrong shape.
        \item \textbf{Spatial inference:} The model correctly mentions variables and values with correct assignments but fails to associate the correct relationship with a side or misidentifies the spatial relationship between two entities in the image. For example, the side is identified as ``opposite'' to an angle when it is actually ``adjacent''. An illustrative example of this error type is shown in \Cref{subfig:wrong_align}. 
            
        \end{itemize}
    \item \textbf{Mathematics Knowledge:} This category represents cases where the model exhibits gaps in mathematical understanding or applies mathematical concepts incorrectly, leading to erroneous results. These errors indicate limitations in the model's conceptual reasoning and its ability to apply mathematical knowledge accurately. \begin{itemize}
            \item \textbf{Math principle:} Mathematics is grounded in a structured system of axioms, theorems, formulas, and principles. The model response contains incorrect formulations or restatements of these elements, such as misstating a theorem, formula, or axiom. \Cref{fig:incorrect_principle} gives an example of this type.
            \item \textbf{Principle application:} The model answer restates a theorem before applying it. Although it correctly recalls and articulates the theorem, an error occurs during its application to the given problem. \Cref{subfig:incorrect_app} gives an example of this type of behavior.
            
            
        \end{itemize}
    \item \textbf{Miscellaneous:} This category includes errors outside the main classifications, such as parsing and approximation errors.
        \begin{itemize}
            \item \textbf{Approximation:} The model's final answer is an approximate value that deviates from the exact answer in the source data or an equivalent symbolic expression, e.g., 17.89 instead of $8\sqrt{5}$, or contains a small numerical approximation error, e.g., 178.2 instead of 178.1. \Cref{subfig:approx_error} shows an example of this type of error. An equality is difficult to establish with parsing logic of this type. 
            \item \textbf{Parse:} The model returns the final answer in an unlikely answer format that the parsing logic cannot recognize. These errors occur infrequently and show high variability, making it challenging to identify a consistent response pattern. \Cref{fig:parse_error} gives an example of this type of error.
        \end{itemize}
\end{itemize}
\Cref{fig:error_types} illustrates the distribution of errors observed in the model's responses. The qwen2.5-vl-72B model exhibited the highest number of errors in the ``Inferring Input'' category, with 65 errors identified among 100 manually evaluated samples. Within this category, ``Extended Inference'' and ``Variable-value assignment'' emerged as the most frequent subtypes. 
The ``Mathematics Knowledge'' category accounted for 23 errors, primarily of the ``Principle Application'' subtype. 
Overall, the error analysis suggests that qwen2.5-vl-72B struggles more with extracting accurate information from images than with performing mathematical reasoning or interpreting textual input. The categories are necessarily limited by the manual evaluation of only 100 samples and should be treated as an illustrative taxonomy rather than an exhaustive account of generative model errors.

\section{Verification with Text-Only Models}

\label{sec:llms_eval}
\begin{table}[ht]
    \centering
    \begin{tabular}{lcc}
       \toprule
       Identifier & {\makecell{Number of\\ parameters}} & HuggingFace Name \\
       \midrule
       
       llama-3.1-8B &8B &\href{https://huggingface.co/meta-llama/Llama-3.1-8B-Instruct}{meta-llama/Llama-3.1-8B-Instruct} \\ \midrule
       qwen2.5-math-7B &7B & \href{https://huggingface.co/Qwen/Qwen2.5-Math-7B-Instruct}{Qwen/Qwen2.5-Math-7B-Instruct} \\ \midrule
       qwen2.5-math-72B & 72B   & \href{https://huggingface.co/Qwen/Qwen2.5-Math-72B-Instruct}{Qwen/Qwen2.5-Math-72B-Instruct} \\ \midrule
       llama-3.3-70B       & 70B &    \href{https://huggingface.co/meta-llama/Llama-3.3-70B-Instruct}{meta-llama/Llama-3.3-70B-Instruct}  \\ 
        
        \toprule
   \end{tabular}
    \caption{Summary of tested LLM models. The letter “B” indicates billions of parameters.}
    \label{tab:model_names_llms}
\end{table}
Experiments are performed on LLMs for \qapairCrit{} and answer accuracy. For all experiments, models from the families of  
Llama~\citep{llama2023}, and
Qwen \citep{qwen2.5-VL} given in \Cref{tab:model_names_llms} are used.

GSM8K contains high school-level mathematics problems~\citep{cobbe2021trainingverifierssolvemath}. It consists of 1,319 text-only questions and does not include any images. This dataset is used to assess the mathematical reasoning capabilities of LLMs.
\begin{table}[!thp]
\centering
\begin{tabular}{lc|ccccc}
  \toprule
    LLM Model &  {Answer accuracy} & \multicolumn{5}{c}{\qapairCrit{}}   \\  \cline{3-7}
   & & {P}& {R}&{S}&{Acc}&{F-S}\\ \midrule
    llama-3.1-8B  &    \underline{71.6} &\underline{56.0} & \underline{34.8} & 72.6 & \underline{53.7}& \underline{42.9} 
    \\
    \midrule
   qwen2.5-math-7B &   94.6 &93.2 & 94.6& 93.1 & 93.9 & 93.9  
   \\
    \midrule
   llama-3.3-70B  &   \textbf{95.8} & 61.9 & 48.8 & \underline{69.9} & 59.4& 54.6
    \\
    \midrule
    qwen2.5-math-72B   &  95.7  &\textbf{98.5}  &   \textbf{95.2}&  \textbf{98.5}& \textbf{96.8} & \textbf{96.8}
    \\
  \bottomrule
  \end{tabular}
    \caption{Performance of text-only LLMs on answer accuracy and \qapairCrit{}. Boldface indicates the best score for the dataset; underlining indicates the lowest.}
    \label{tab:all_gsm}
\end{table}
As LLMs accept only text inputs, GSM8K is used to evaluate their output performance. \Cref{tab:all_gsm} reports the final answer accuracy and metric scores for the \qapairCrit{} task for models from the Qwen and Llama families. qwen2.5-math-7B, llama-3.3-70B, and qwen2.5-math-72B achieve nearly identical answer accuracies. In contrast, llama-3.1-8B attains an accuracy below 80\%, and llama-3.1-8B and llama-3.3-70B perform poorly on the \qapairCrit{} task. The Qwen models, qwen2.5-math-7B and qwen2.5-math-72B, demonstrate substantially stronger verification performance across the evaluation metrics. In particular, qwen2.5-math-72B achieves the strongest overall results, with near-ceiling performance on the \qapairCrit{} task.


\section{Parsing logic}

\begin{lstlisting}[language=Python, caption=Parse logic for model answer. ``text'' represents model answer field., label=code1]
def extract_answer(text):
    # list of possible markers for the position of the answer
    split1= text.rsplit('####', 1)
    split2 = text.rsplit('\\boxed{', 1)
    split3 = text.rsplit('**Final Answer:**')
    split4 = text.rsplit('**Answer:**')
    # code continues....
\end{lstlisting}

\begin{lstlisting}[language=Python, caption=Parse logic for ``cardinality'' detection for \existSolution{}. ``text'' represents model answer field., label=code2]
def cardinality_in_text(text):
    # list of possible markers for the correct detection
    if '= any real number.' in text.lower() or 'no unique solution' in text.lower() or \ 
'no unique solution' in text.lower() or 'no standard solution' in text.lower() \
    or 'true for any value of' in text.lower() or 'infinitely many solution' in text.lower() or 'not uniquely determined' in text.lower():
        return 'infinite solution'
    # code continues....
\end{lstlisting}
\clearpage
\section{Error examples}


\clearpage

\section{\newdataName{} description}
\label{sec:new_data_desc}

\begin{table}[!thp]
     \centering
     \small
     \begin{tabular}{p{0.2\linewidth}|p{0.16\linewidth}|p{0.58\linewidth}}
     \toprule
     Sample Image & Total Samples & Sample Question \\ \midrule
     \raisebox{-\totalheight}{\includegraphics[width=0.2\textwidth]{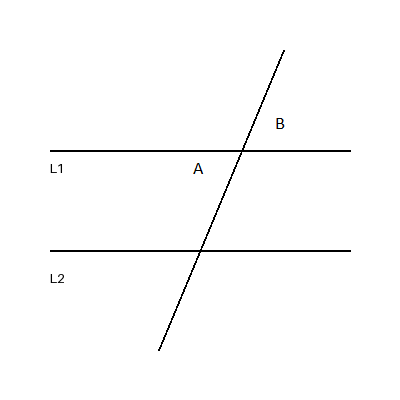}} & 200&{In the diagram, lines L1 and L2 are parallel, and a transversal intersects both, creating an angle A measuring 40 degrees. What is the measure of angle B?} \\ \midrule
     \raisebox{-\totalheight}{\includegraphics[width=0.2\textwidth]{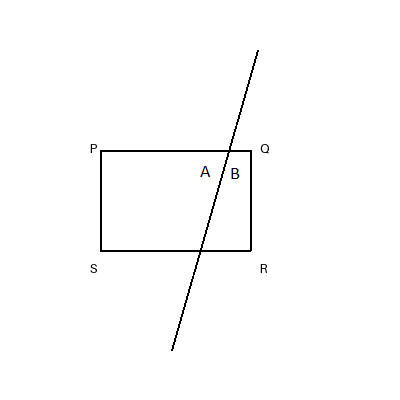}} &48 &{In the diagram, PQRS is a rectangle, and a transversal intersects two sides, creating an angle A measuring 40 degrees. What is the measure of angle B?} 
     \\ \midrule
      
      
      \raisebox{-\totalheight}{\includegraphics[width=0.2\textwidth]{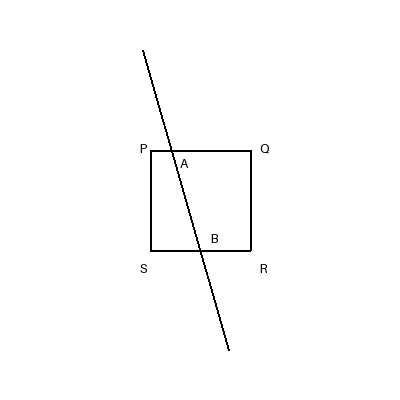}} & 48 &{In the diagram, PQRS is a square, and a line crosses two sides, forming a 40-degree angle at point A. What is the measure of angle B?}
      \\ \midrule
      \raisebox{-\totalheight}{\includegraphics[width=0.2\textwidth]{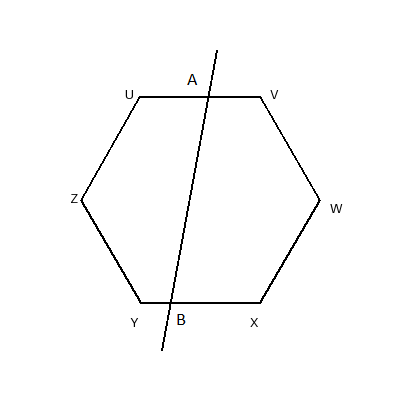}} &48&{In the figure, UVWXYZ is a regular hexagon, and a transversal intersects two sides, forming a 140-degree angle labeled A. What is the measure of angle B?} \\ \midrule
      \raisebox{-\totalheight}{\includegraphics[width=0.2\textwidth]{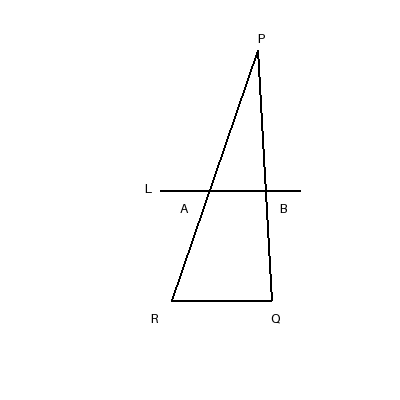}}
      & 56 & {In the diagram, PQR is a triangle, and a line L, parallel to side QR, cuts the other two sides at points A and B. If AB=4, QR=24 and BQ=45, what is the length of side PB, rounded to the nearest integer?}
      \\ \midrule
     
      \end{tabular}
     \caption{Description of \newdataName{}. All questions can be solved using properties of parallel lines, triangles, rectangles, squares, pentagons, hexagons and trapezoids. }
     \label{tab:new_data_1}
\end{table}
\addtocounter{table}{-1}
\begin{table}[!thp]
     \centering
     \small
     \begin{tabular}{p{0.2\linewidth}|p{0.16\linewidth}|p{0.58\linewidth}}
     \toprule
     Sample Image & Total Samples & Sample Question\\ \midrule
      \raisebox{-\totalheight}{\includegraphics[width=0.2\textwidth]{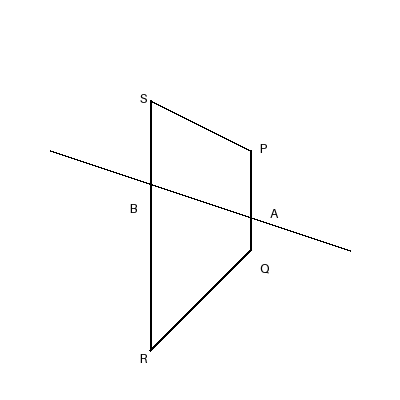}}
      &48& {PQRS is a trapezoid intersected by a line, forming a 140-degree angle labeled A. What is the measure of angle B?}\\ \midrule
      \raisebox{-\totalheight}{\includegraphics[width=0.2\textwidth]{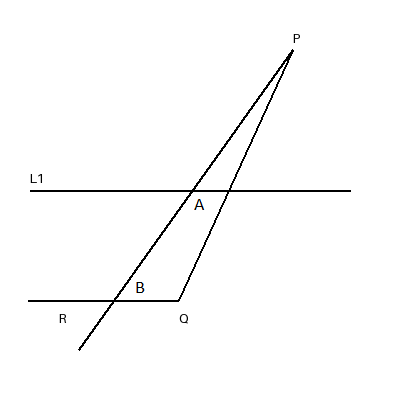}} & 80 & {The figure shows a transversal L1 parallel to a side of triangle PQR cuts other two sides, creating a 140-degree angle labeled A. What is the value of angle B?}\\ \midrule \raisebox{-\totalheight}{\includegraphics[width=0.2\textwidth]{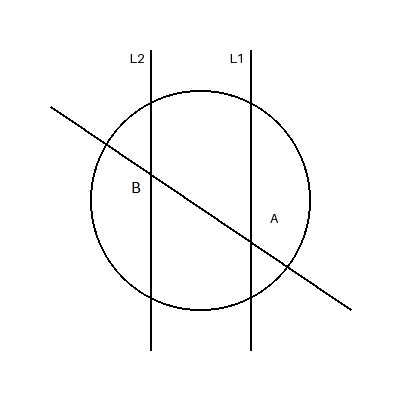}}& 48 & {The diagram shows two parallel lines, L1 and L2, being intersected by another line and a circle, forming a 140-degree angle at point A. What is the value of angle B?} \\ \midrule  
 \raisebox{-\totalheight}{\includegraphics[width=0.2\textwidth]{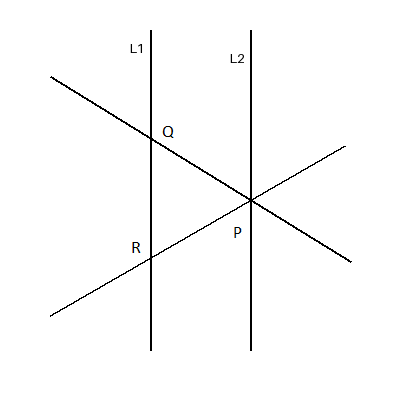}} & 110&{In the diagram, lines L1 and L2 are parallel, and two lines meet at a point on L2, forming a 41-degree angle at point P and an angle Q measuring 141 degrees. What is the measure of angle R?} \\ \midrule \raisebox{-\totalheight}{\includegraphics[width=0.2\textwidth]{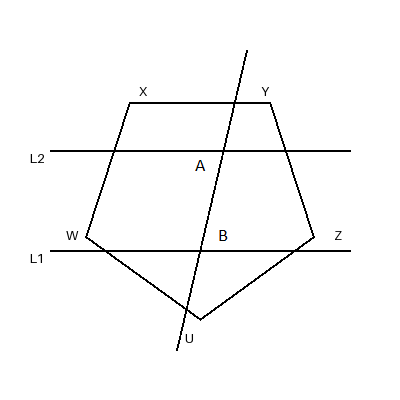}} & 96&{In the diagram, UVWXY is a pentagon, and lines L1 and L2 are parallel. A transversal cuts them, creating an angle A measuring 65 degrees. What is the measure of angle B?}
     \\ \bottomrule
     \end{tabular}
     \caption{(continued) Description of \newdataName{}. All questions can be solved using properties of parallel lines, triangles, rectangles, squares, pentagons, hexagons and trapezoids. }
\end{table}

\Cref{tab:new_data_1} gives a brief visual description of \newdataName{} for ``Identical QA''. 


\clearpage

\section{\secondNewData{} description}
\label{sec:second_new_data}
\begin{table}[!htp]
    \centering
    \small
    \begin{tabular}{p{0.2\linewidth}|p{0.45\linewidth}|p{0.12\linewidth}|p{0.12\linewidth}}
    \toprule
     Sample Image& Sample Question & Solution &Solution Cardinality\\ \midrule
  NA & If 2x + y + z = 10, 4x + 2y + 2z = 2 and x + y + z = 4. Find x.&\{ \}&0. \\ \midrule
    NA & {If  y = 3 and w + x = 5. Find w.} &\{5-x: x$\in \mathbb{R}$\} &$\infty$ \\ \midrule
    
\raisebox{-\totalheight}{\includegraphics[width=0.22\textwidth]{img/exist_soln/img1.pdf}} &
   {In the figure, PQR is a triangle, and a line L1, parallel to side QR, cuts the other two sides, forming a 125-degree angle labeled A. If angle S measures 59 degrees, what is the measure of angle B?}&\{ \}& 0\\ \midrule
\raisebox{-\totalheight}{\includegraphics[width=0.22\textwidth]{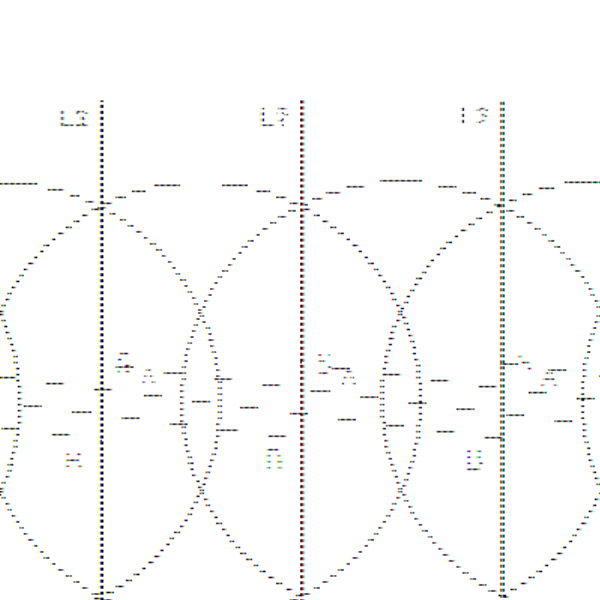}} &
   {In the figure, lines L1 and L2 are parallel, and a transversal cuts across them, forming an angle A of 110 degrees. If angle S measures 109 degrees, what is the measure of angle B?} & \{ \} &0\\ \toprule
    \end{tabular}
    \caption{Examples of mathematical problems with no valid solution or infinitely many solutions present in \secondNewData{}.}
    \label{tab:exist_sol_exam}
\end{table}

\newpage
\section{Examples}
This section contains responses from qwen2.5-vl-72B when given ``identical'' questions from \newdataName{}, \textsc{sub-MathVista} and \textsc{sub-}MATH-V.
\begin{table}[ht]
\small
\centering
\begin{tabular}{p{.14\textwidth}p{.06\textwidth}p{.04\textwidth}p{0.68\textwidth}}
  \toprule
  Question & {Image} & {Answer}&{qwen2.5-vl-72B}\\ \midrule
  As shown in the figure, lines L1 and L2 are parallel to each other, and another line cuts both lines, forming an angle A of 80. What is the value of angle B? & \Cref{subfig:horizontal}& 100& 1. Since lines L1 and L2 are parallel, and a transversal line intersects them, the angles formed by the transversal with the parallel lines have specific relationships. Specifically, corresponding angles are equal when a transversal intersects two parallel lines.
   
  2. Angle A and angle B are corresponding angles because they are on the same side of the transversal and above the parallel lines L1 and L2 respectively. Therefore, angle A is equal to angle B.

  3. Given that angle A is 80 degrees, angle B must also be 80 degrees due to the property of corresponding angles being equal.

  \#\#\#\#80 \\ \midrule

  As shown in the figure, lines L1 and L2 are parallel to each other, and another line cuts both lines, forming an angle A of 80. What is the value of angle B? & \Cref{subfig:vertical}&100 &1. Since lines L1 and L2 are parallel, and a transversal line intersects them, the angles formed by the transversal with the parallel lines have specific relationships. Specifically, corresponding angles are equal, alternate interior angles are equal, and consecutive interior angles are supplementary (add up to 180 degrees).

  2. Angle A and angle B are consecutive interior angles because they are on the same side of the transversal and between the two parallel lines. Therefore, they must add up to 180 degrees.

  3. Given that angle A is 80 degrees, we can find angle B by subtracting the measure of angle A from 180 degrees:  
     $180 - 80 = 100$

  \#\#\#\#100 \\ 
  \toprule

  \end{tabular}
  \caption{Model answer examples from \newdataName{} by qwen2.5-vl-72B for \identQConsistent{}.}
  \label{tab:conformist_parallel}
\end{table}

\begin{table}[ht]
\small
  \centering
  \begin{tabular}{p{.14\textwidth}p{.06\textwidth}p{.04\textwidth}p{0.68\textwidth}}
  \toprule
    Question & Image & Answer&qwen2.5-vl-72B\\ \midrule
    Subtract all small red objects. Subtract all small cyan matte spheres. How many objects are left?& \Cref{subfig:og_mvista}& 6& 1. First, count the total number of objects in the image: There are 8 objects in total.2. Identify and subtract the small red object: There is 1 small red cylinder.3. Identify and subtract the small cyan matte sphere: There is 1 small cyan matte sphere.4. Perform the subtraction: Start with 8 objects, subtract 1 small red cylinder, and then subtract 1 small cyan matte sphere. This gives us $(8 - 1 - 1 = 6)$.\#\#\#\#6\\ \midrule
    Subtract all small red objects. Subtract all small cyan matte spheres. How many objects are left?& \Cref{subfig:flip_mvista}& 6&1. First, count the total number of objects in the image: There are 9 objects in total. 2. Identify and subtract all small red objects: There is 1 small red cylinder. 3. Identify and subtract all small cyan matte spheres: There is 1 small cyan matte sphere. 4. Calculate the remaining objects: Start with 9 objects, subtract 1 small red object, and then subtract 1 small cyan matte sphere. This gives us $(9 - 1 - 1 = 7)$.\#\#\#\#7 \\ 
  \bottomrule
\end{tabular}
\caption{Model answer examples for \identQConsistent{} in qwen2.5-vl-72B from \textsc{sub-MathVista}.}
\label{tab:conformist_mvista}
\end{table}

\begin{table}[ht]
\small
\centering
\begin{tabular}{p{.14\textwidth}p{.06\textwidth}p{.04\textwidth}p{0.68\textwidth}}
\toprule
Question & Image & Answer&qwen2.5-vl-72B\\ \midrule
 A wooden block has 8 vertices. One vertex is cut off now (see the picture). How many vertices has the block now?& \Cref{subfig:horizontal_mvison}& 10& 1. Initially, the wooden block has 8 vertices. 2. When one vertex is cut off, it is replaced by a new triangular face. This triangular face introduces 3 new vertices. 3. However, these 3 new vertices replace the single vertex that was removed. Therefore, the net change in the number of vertices is an increase of 2 (3 new vertices - 1 removed vertex). Final calculation:  Initial vertices: 8  Net change in vertices: +2  Total vertices now: 8 + 2 = 10 \#\#\#\#10\\ \midrule
A wooden block has 8 vertices. One vertex is cut off now (see the picture). How many vertices has the block now?& \Cref{subfig:vertical_mvison}& 10&1. Initially, the wooden block has 8 vertices. 2. When one vertex is cut off, it creates a new triangular face where the vertex was removed. 3. This new triangular face adds 3 new vertices to the block. 4. Therefore, the total number of vertices after cutting off one vertex is calculated as follows:     Initial vertices + New vertices from the cut = Total vertices     8 + 3 = 11  \#\#\#\#11\\
\toprule
\end{tabular}
\caption{Model answer examples for \identQConsistent{} by qwen2.5-vl-72B from \textsc{sub-}MATH-V.}
\label{tab:conformist_mvision}
\end{table}

\end{document}